%% file: main.tex
\documentclass[10pt,twocolumn,letterpaper]{article}
\usepackage{cvpr}
\input{preamble}

\definecolor{cvprblue}{rgb}{0.21,0.49,0.74}
\usepackage[pagebackref,breaklinks,colorlinks,allcolors=cvprblue]{hyperref}
\def\confName{CVPR}
\def\confYear{2027}
\title{FedCAE: Curvature-Aware Evidence for Federated Multi-Label Recognition}
\author{Junkai Hou, Zhu Meng, Fei Su, Zhicheng Zhao\\
Beijing University of Posts and Telecommunications\\
{\tt\small \{houjunkai,bamboo,sufei,zhaozc\}@bupt.edu.cn}}
\begin{document}
\maketitle
\input{sec/abstract}
\input{sec/introduction}
\input{sec/related}
\input{sec/method}

\input{sec/experiments}

\input{sec/ablation_studies}
\input{sec/discussion}
% The disclosure and references start after the eight-page main text.
\clearpage
\section*{LLM Usage Statement}
A large language model was used to assist with manuscript editing, \LaTeX{} formatting, and checking calculations.

{\small\bibliographystyle{ieeenat_fullname}\bibliography{main}}
\clearpage
% Supplementary material follows the main paper and its references.
\input{sec/X_suppl}

\input{sec/B_experimental_protocol}

\end{document}

%% file: preamble.tex
\usepackage[T1]{fontenc}
\usepackage{graphicx}
\usepackage{amsmath,amssymb}
\usepackage{booktabs}
\usepackage{multirow}
\usepackage{microtype}
\usepackage{array}
\usepackage{colortbl}
\newcommand{\comparisonTableStyle}{%
  \fontsize{8.5}{9.5}\selectfont
  \renewcommand{\arraystretch}{1.0}%
  \setlength{\extrarowheight}{0pt}%
}
\usepackage{algorithm}
\usepackage{algpseudocode}
\makeatletter
\AtBeginDocument{\def\theHALG@line{\thealgorithm.\arabic{ALG@line}}}
\makeatother
\newcommand{\method}{FedCAE}
\newcommand{\raw}{\mathrm{r}}
\newcommand{\evid}{\mathrm{e}}
\newcommand{\sig}{\sigma}
\newcommand{\R}{\mathbb{R}}
\newcommand{\D}{\mathcal{D}}

\DeclareMathOperator{\logit}{logit}

%% file: sec/abstract.tex
\begin{abstract}
Identifying co-occurring categories across clients with heterogeneous label distributions remains a key challenge in federated multi-label recognition. Current prompt-based approaches often underutilize frozen visual features, and their optimization is further hindered by strong feature correlations. This paper addressed these limitations by introducing FedCAE, a Curvature-Aware Evidence framework. FedCAE augments prompt-based prediction with an independently supervised evidence branch to establish a direct label-predictive decision boundary. To ensure efficient optimization under fixed communication budgets, we design a shared curvature preconditioner with client-specific spectral step sizes. Furthermore, a decoupled training paradigm and validation-driven probability fusion are proposed to optimally combine the evidence and prompt predictors without compromising their individual objectives. Experimental results show that FedCAE yields state-of-the-art results across standard three benchmarks including VOC2007, COCO2014 and NUS-WIDE. Our code will be released soon.
\end{abstract}

%% file: sec/introduction.tex
\section{Introduction}
\label{sec:intro}
Federated multi-label recognition must identify co-occurring categories despite differences in their prevalence and appearance across clients. Objects within one image may differ substantially in size, visibility, and spatial extent, making a single scene-level description insufficient for category discrimination. Frozen vision--language models such as CLIP provide transferable visual--semantic representations without requiring each client to train a visual encoder~\cite{radford2021clip}. Prompt learning adapts these representations through compact trainable parameters, offering a practical alternative to full model updates~\cite{zhou2022coop,zhou2022cocoop,khattak2023maple}. The central challenge is to preserve this semantic prior while learning which visual features distinguish each category under heterogeneous client supervision.

\begin{figure}[t]
\centering
\includegraphics[pagebox=cropbox,width=\columnwidth]{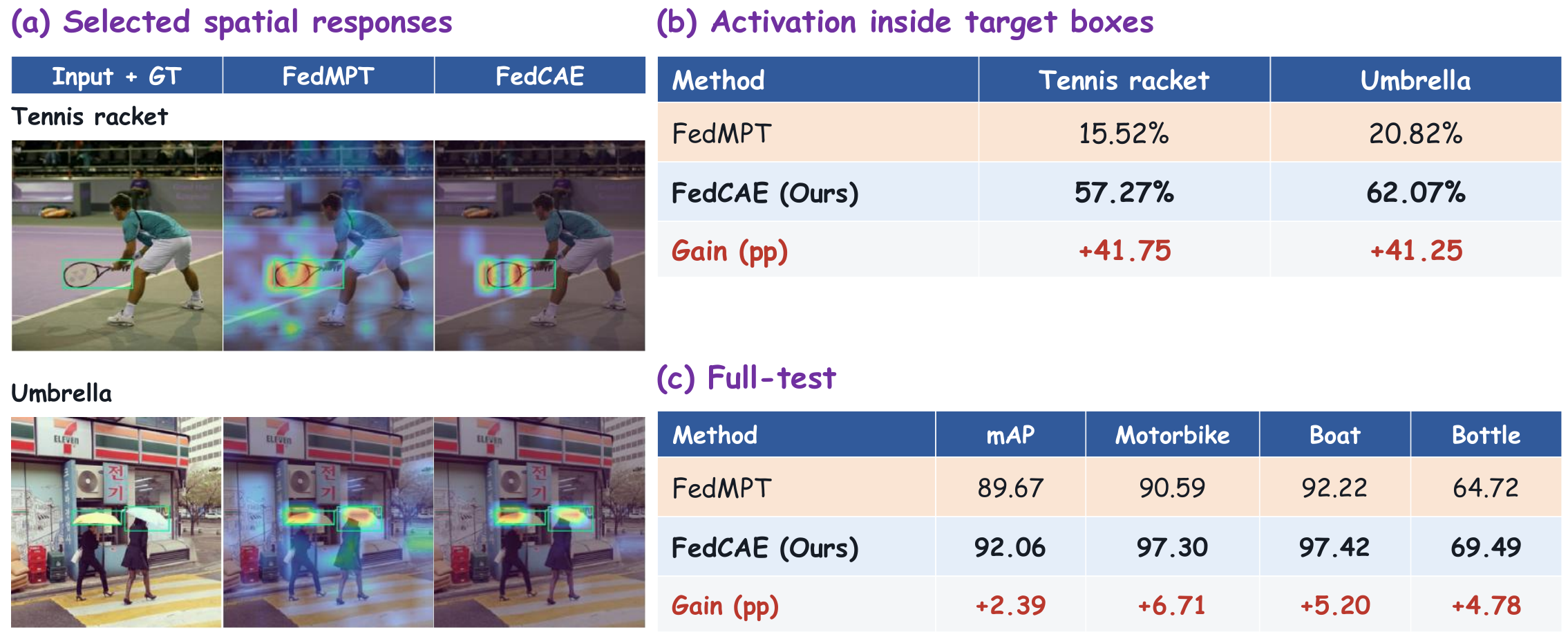}
\caption{\textbf{From semantic matching to label-predictive evidence.} Panels (a,b) show selected same-checkpoint prompt and evidence responses, labeled FedMPT/FedCAE. Panel (c) demonstrates that complementing the shared frozen backbone with an independently supervised evidence head yields substantial quantitative gains over the FedMPT reference.}
\label{fig:problem-evidence}
\end{figure}

\begin{figure}[t]
\centering
\includegraphics[width=.82\columnwidth]{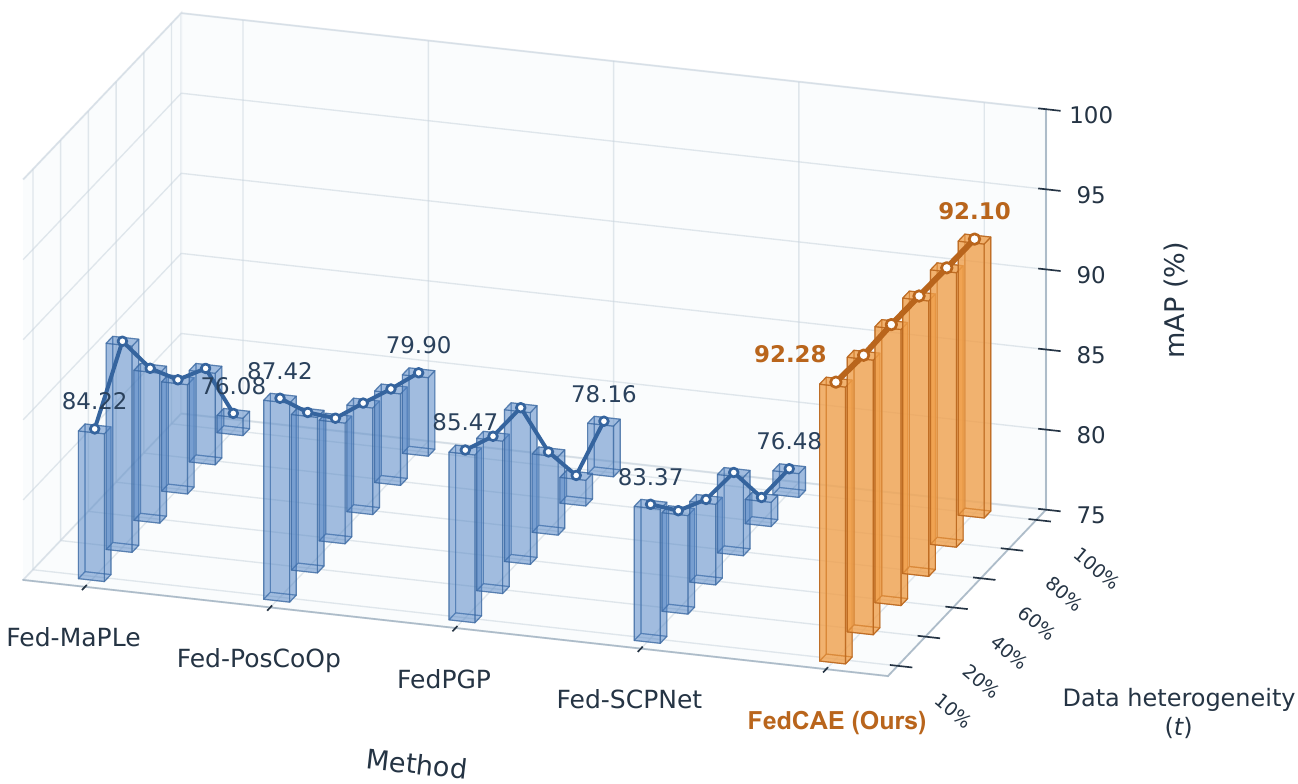}
\caption{\textbf{Robustness against data heterogeneity (t).} Unlike existing baselines that suffer from severe performance fluctuations, FedCAE maintains a highly stable mAP (92.10\%--92.28\%) across all heterogeneity settings.}
\label{fig:heterogeneity}
\end{figure}

\begin{figure*}[t]
\centering
\includegraphics[width=\textwidth]{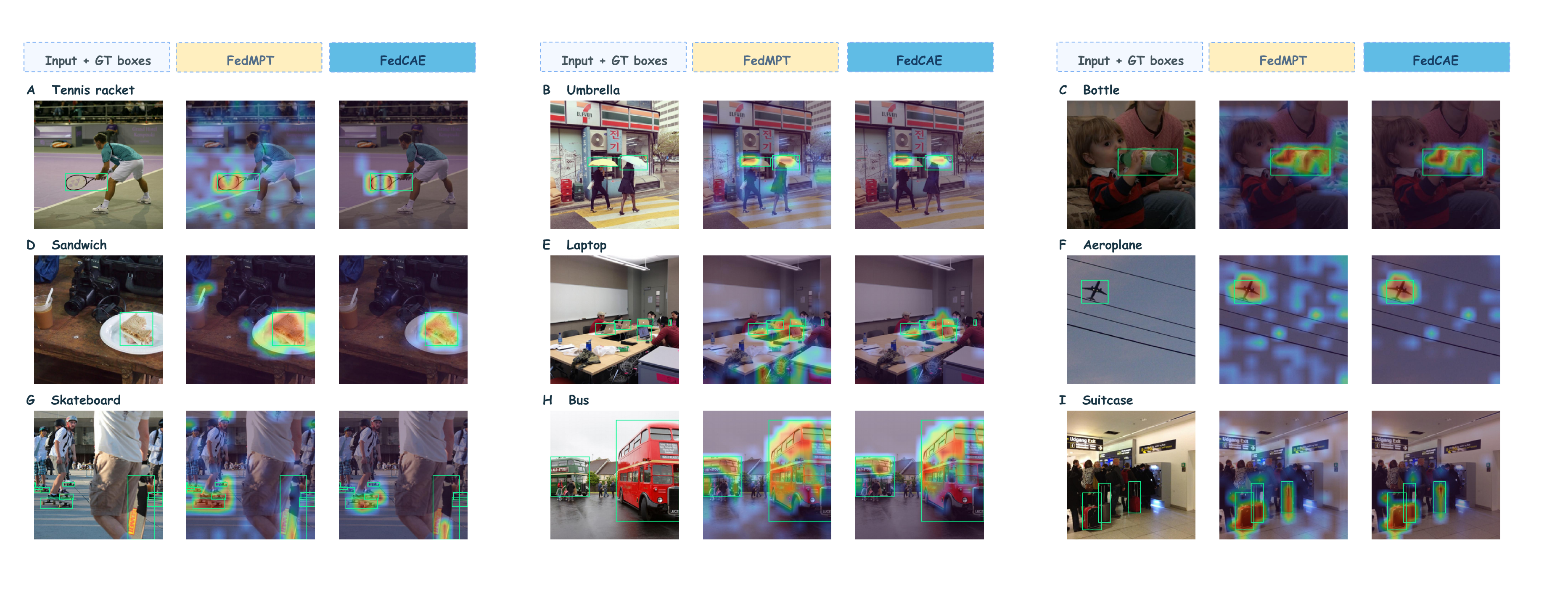}
\caption{\textbf{Visualization of localized visual evidence.} Compared to the diffuse spatial activations of the FedMPT baseline, FedCAE consistently yields highly concentrated responses that tightly align with the ground-truth target boxes (green).}
\label{fig:cam-nine-cases}
\end{figure*}

Existing adaptation methods address different parts of this challenge. CoOp replaces manually designed textual context with learned prompts, while CoCoOp conditions prompts on the input image to improve their adaptability~\cite{zhou2022coop,zhou2022cocoop}. MaPLe extends prompt adaptation to both the visual and textual pathways, coordinating the two modalities while retaining pretrained encoder weights~\cite{khattak2023maple}. These designs make adaptation economical, but their predictions still depend on compatibility with textual category representations. For multi-label recognition, DualCoOp uses positive and negative prompts, and PatchCT aligns patch and label sets through conditional transport~\cite{sun2022dualcoop,li2023patchct}. They accommodate multiple category responses and distributed visual evidence, yet semantic alignment alone does not establish whether a response reflects the target object or correlated context.

FedMPT~\cite{fedmptcode} brings condition-dependent prompt learning to the federated setting and aggregates patch--text scores. Its compact prompts support collaborative adaptation, while local matching lets spatially separated regions contribute to category predictions. However, the selected examples in \cref{fig:problem-evidence,fig:cam-nine-cases} also show responses extending into background clutter and other objects outside target boxes. A nearby person, co-occurring object, or scene context can therefore receive a strong category response despite lying outside the annotated target region. These examples motivate a distinction between semantic compatibility and visual discrimination. Can a directly supervised decision function extract complementary label evidence from the same frozen representation? This motivates our \emph{evidence branch}, a regularized visual classifier learned from image-level labels independently of the prompt objective. The selected visualizations illustrate this motivation.

Adding this classifier raises a second question: how should clients optimize it efficiently? Federated prompt methods share compact adaptation parameters, while FedProx and SCAFFOLD address heterogeneous local updates through proximal regularization and control variates, respectively~\cite{guo2024promptfl,lu2023fedclip,li2020fedprox,karimireddy2020scaffold}. These approaches address collaboration and client drift, but aggregating classifier parameters does not itself remove correlations among their input features. Standardization equalizes feature scales while leaving cross-feature correlations, which can make evidence fitting poorly conditioned. Different client distributions further induce different local curvature, so a shared learning rate must accommodate their distinct stability requirements. This motivates treating the evidence head's update geometry as an explicit design problem, alongside the choice of prediction function.

Our \emph{curvature preconditioner} (CP) derives a shared metric from aggregated feature Gram matrices using an upper bound on logistic curvature. The metric corrects coupled feature directions, and client-specific spectral step sizes account for the remaining local curvature. Because the visual encoder is frozen, one metric factorization serves all categories and communication rounds. The resulting bound guarantees descent of each local objective at its update step. Matched controls in \cref{sec:core-ablation} test whether this geometric correction translates into faster optimization and better recognition under a fixed round budget.

FedCAE thus specifies both \emph{what decision function to learn} and \emph{how clients update it}. We train the evidence and prompt branches independently, preserving the prompt objective. At inference, validation-selected probability interpolation combines their predictions. Experiments on VOC, COCO, and NUS-WIDE evaluate predictive capacity, update geometry, and recognition across client configurations. A separate study examines heterogeneous label visibility.

Our contributions are:
\begin{itemize}
    \item \textbf{Direct supervised evidence.} An independent visual readout learns class-specific decision functions from frozen features and image-level labels, complementing prompt-based semantic matching.
    \item \textbf{Curvature-aware federated learning.} A reusable, class-independent metric and client-specific spectral steps address feature correlations and provide a local descent bound.
    \item \textbf{Mechanism-focused evaluation.} Matched controls examine the contributions of the evidence head and CP across three benchmarks, while a separate label-visibility study reports test-set results.
\end{itemize}

%% file: sec/related.tex
\section{Related work}
\label{sec:related}
\paragraph{Federated representation and prompt learning.}
FedBN retains client-specific batch normalization to address feature shift~\cite{li2021fedbn}. MOON uses model-level contrastive learning to correct local representation drift~\cite{li2021moon}. FedRep alternates between client-specific heads and a shared representation, separating local decisions from common features~\cite{collins2021fedrep}. With frozen foundation models, PromptFL collaboratively learns prompt tokens, reducing the parameters updated and communicated~\cite{guo2024promptfl}. FedCLIP instead introduces attention-based adapters for generalization and personalization~\cite{lu2023fedclip}. FedOTP learns global and local prompts, using unbalanced optimal transport to align local visual features with consensus and personalized knowledge~\cite{li2024fedotp}. Deng et al.'s SGPT combines shared and group-specific prompts with a selection module that adapts to heterogeneous client distributions~\cite{deng2024fedpgp}. FedMPT extends prompt adaptation to multi-label prediction through condition-dependent prompts and aggregated patch--text scores~\cite{fedmptcode}.

\paragraph{Multi-label recognition.}
CNN-RNN jointly embeds images and label sequences to model category dependencies~\cite{wang2016cnnrnn}. The Spatial Regularization Network learns label attention maps and spatial relations using image-level supervision~\cite{zhu2017srrn}. ML-GCN propagates label embeddings over a co-occurrence graph to construct dependent classifiers~\cite{chen2019mlgcn}. ML-Decoder uses attention queries and group decoding for scalable classification~\cite{ridnik2023mldecoder}. To address imbalance, Asymmetric Loss suppresses easy negatives, while Distribution-Balanced Loss reweights examples using label co-occurrence and positive-negative imbalance~\cite{ridnik2021asl,wu2020distribution}. Class-Aware Selective Loss uses class priors and instance-level likelihoods to handle missing annotations~\cite{benbaruch2022scob}. Vision-language methods introduce textual category knowledge. DualCoOp learns positive and negative prompts per category, whereas PatchCT aligns patch and label sets through bidirectional conditional transport~\cite{sun2022dualcoop,li2023patchct}. FedCAE complements semantic matching with category-specific visual decision boundaries learned from image-level labels.

%% file: sec/method.tex
\section{Method}
\label{sec:method}
\begin{figure*}[t]
\centering
\includegraphics[width=\textwidth]{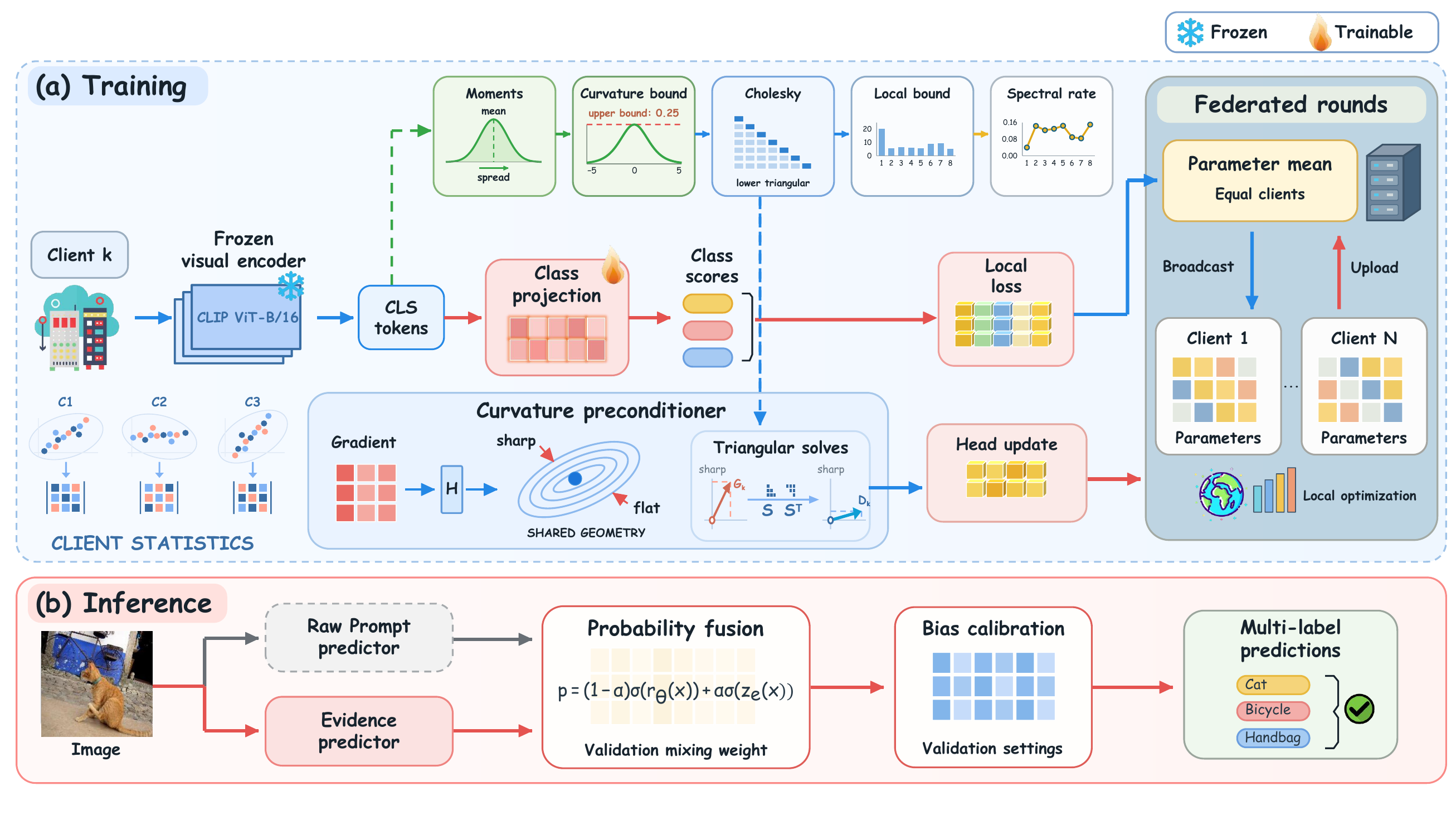}
\caption{\textbf{FedCAE: a discriminative evidence path with curvature-aware learning.} \textbf{(a) Training.} The independently supervised evidence branch uses a shared curvature preconditioner (CP), client-specific spectral step sizes, local optimization, and server averaging. \textbf{(b) Inference.} At inference, validation-guided probability fusion seamlessly combines the evidence predictions with the Raw Prompt Predictor (RPP).}
\label{fig:architecture}
\end{figure*}

\paragraph{Design overview.}
Client $k$ holds $\D_k=\{(x_i,y_i)\}_{i=1}^{n_k}$, where $y_i\in\{0,1\}^{L}$ and $N=\sum_k n_k$. A frozen backbone supplies the shared representation. The raw prompt predictor (RPP) produces semantic-matching logits $r_\theta(x)\in\R^L$. FedCAE learns a supervised evidence head $B$ independently of $\theta$ and uses CP to adapt its update geometry (\cref{fig:architecture}).

\subsection{Learning a label-predictive evidence branch}
\label{sec:supervised-evidence}
Image-level supervision learns a visual boundary for each category. Let $h(x)\in\R^{d}$, with $d=512$, denote the frozen, unprompted CLS embedding. We cache features in half precision, promote them to float32 through $Q_{16}$, and define
\begin{equation}
 u_i=\frac{Q_{16}(h(x_i))}{\|Q_{16}(h(x_i))\|_2},\quad
 v_i=(u_i-\mu)\oslash s,\quad
 z_i^{\evid}=v_i^\top W+b.
 \label{eq:standardize}
\end{equation}
Fitting-only counts and feature moments determine the aggregated mean $\mu$ and population standard deviation $s$, floored at $10^{-12}$. Held-out images reuse these statistics. Standardization gives regularization a consistent coordinate scale, while CP handles the remaining correlations.

Write $A_k=[V_k,\mathbf1]$, $B=[W;b^\top]$, and $\Gamma=\operatorname{diag}((CN)^{-1}I_d,0)$. We fit the evidence head with the regularized multi-label logistic objective
\begin{equation}
 \begin{aligned}
 F_k(B)&=\frac{1}{n_k}\sum_{i\in\D_k}\sum_{c=1}^L
 \ell(a_i^\top B_{:c},y_{ic})+\tfrac12\operatorname{tr}(B^\top\Gamma B),\\
 \ell(q,y)&=\log(1+\exp(q))-yq.
 \end{aligned}
 \label{eq:local-evidence}
\end{equation}
The bias is unpenalized, and $C$ controls weight regularization. The global objective $F_\omega=\sum_k\omega_kF_k$ supports sample-weighted or equal-client fitting with $(d+1)L$ trainable parameters.

For category $c$, let $p_{k,c}=\sig(A_kB_{:c})$ and $D_{k,c}=\operatorname{diag}(p_{k,c}\odot(1-p_{k,c}))$. Differentiating the evidence objective gives
\begin{equation}
 \begin{aligned}
 \mathcal H_{k,c}(B)&:=\nabla^2_{B_{:c}}F_k
 =\frac{A_k^\top D_{k,c}A_k}{n_k}+\Gamma,\\
 \nabla^2_{\operatorname{vec}(B)}F_k
 &=\operatorname{blkdiag}_{c=1}^{L}\bigl(\mathcal H_{k,c}(B)\bigr).
 \end{aligned}
 \label{eq:evidence-hessian}
\end{equation}
The block-diagonal Hessian separates category-specific boundaries, with curvature determined by shared features and prediction uncertainty.

The two training paths satisfy
\begin{equation}
 \nabla_\theta F_\omega=0,\qquad
 \nabla_B\mathcal L_{\mathrm{RPP}}=0.
 \label{eq:decoupled-gradients}
\end{equation}
This decoupling trains label discrimination independently of prompt adaptation.

\subsection{Curvature-aware federated evidence learning}
\label{sec:curvature}
\paragraph{A shared metric from logistic curvature.}
For any category $c$, the logistic second derivative satisfies $\sig(q)(1-\sig(q))\leq1/4$. Consequently,
\begin{equation}
 \nabla^2F_{k,c}\preceq\frac{A_k^\top A_k}{4n_k}+\Gamma=:M_k.
 \label{eq:curvature-bound}
\end{equation}
This bound is independent of category and head iterate. Aggregating feature Gram matrices gives
\begin{equation}
 H=\frac{1}{4N}\sum_k A_k^\top A_k+\Gamma=SS^\top.
 \label{eq:global-curvature}
\end{equation}
For finite $C>0$, $H$ is positive definite and has Cholesky factor $S$. It captures scale and cross-feature coupling. With frozen features, one Gram aggregation and factorization serve all $L$ classifiers and rounds.

\paragraph{Client-specific stability in shared coordinates.}
The sample-weighted $H$ defines shared coordinates, while $M_k$ captures local feature distributions. In coordinates $U=S^\top B$, client $k$ has the following smoothness bound and step:
\begin{equation}
 L_k=\lambda_{\max}(S^{-1}M_kS^{-\top}),\qquad
 \eta_k=\frac{0.8}{L_k}.
 \label{eq:spectral-rate}
\end{equation}
Equivalently, $L_k$ is the largest ratio between local and shared curvature:
\begin{equation}
 L_k=\max_{q\ne0}\frac{q^\top M_kq}{q^\top Hq},\qquad
 \nabla_U^2F_{k,c}\preceq L_kI.
 \label{eq:relative-curvature}
\end{equation}
Thus $H$ corrects coupled directions, and $\eta_k$ adapts to the remaining local curvature. Starting from $B_k^{u,0}=B^u$, each client updates
\begin{align}
 G_k(B)&=\frac{A_k^\top[\sig(A_kB)-Y_k]}{n_k}+\Gamma B,
 \label{eq:client-gradient}\\
 HD_k^{u,j}&=G_k(B_k^{u,j}),\nonumber\\
 B_k^{u,j+1}&=B_k^{u,j}-\eta_kD_k^{u,j}.
 \label{eq:preconditioned-update}
\end{align}
Writing $\|\Delta\|_H^2=\operatorname{tr}(\Delta^\top H\Delta)$ and $\langle G,\Delta\rangle=\operatorname{tr}(G^\top\Delta)$, the curvature bound gives
\begin{equation}
 F_k(B+\Delta)\leq F_k(B)+\langle G_k,\Delta\rangle
 +\frac{L_k}{2}\|\Delta\|_H^2.
 \label{eq:curvature-majorizer}
\end{equation}
Since $\eta_k^{-1}=1.25L_k$, CP minimizes a conservative quadratic model:
\begin{equation}
 \begin{aligned}
 \Delta_k^*&=\arg\min_{\Delta}\left\{\langle G_k,\Delta\rangle
 +\frac{\|\Delta\|_H^2}{2\eta_k}\right\}\\
 &=-\eta_k H^{-1}G_k.
 \end{aligned}
 \label{eq:metric-proximal-step}
\end{equation}
Cholesky solves avoid an explicit inverse. Substituting the update into \cref{eq:curvature-majorizer} gives
\begin{equation}
 F_k(B-\eta_kH^{-1}G_k)\leq F_k(B)
 -0.6\eta_k\|H^{-1/2}G_k\|_F^2.
 \label{eq:local-descent}
\end{equation}
The descent guarantee applies to each client's local step; client averaging may change the global objective.

After $J$ local steps, equal-client averaging produces
\begin{equation}
 B^{u+1}=\frac1K\sum_k B_k^{u,J},\qquad B^0=0.
 \label{eq:evidence-fedavg}
\end{equation}
We use $J=5$ and 100 full-participation rounds with fixed metrics and rates, amortizing setup across labels and updates.

\subsection{Connecting evidence and prompt predictions}
\label{sec:dual-output}
At inference, we interpolate the independently learned RPP and evidence probabilities, then apply a global logit offset:
\begin{align}
 p_{ic}&=(1-\alpha)\sig(r_\theta(x_i)_c)+\alpha\sig(z^{\evid}_{ic}),
 \label{eq:fusion}\\
 z_{ic}&=\logit(\operatorname{clip}(p_{ic},\epsilon,1-\epsilon))+\delta,
 \label{eq:calibration}
\end{align}
where $\epsilon=10^{-12}$ and $\alpha,\delta$ are global scalars. The offset yields $\hat y_{ic}=\mathbf1[p_{ic}\geq\sig(-\delta)]$ without changing within-class ranking. At $(\alpha,\delta)=(0,0)$, the endpoint returns RPP logits exactly. Validation selects the fusion weight $\alpha$ and offset $\delta$ for inference.

\input{sec/algorithm_fedcae}

%% file: sec/algorithm_fedcae.tex
\begin{algorithm}[t]
\caption{Curvature-aware evidence learning in \method{}}
\label{alg:fedcae}
\small
\begin{algorithmic}[1]
\Require Client fitting sets $\mathcal T_k$, validation $\mathcal V$, frozen CLIP, branch budgets $T_{\raw},T_{\evid}$, local steps $J$.
\State Extract frozen CLS features; normalize and standardize using fitting-only statistics (\cref{eq:standardize}).
\State Form $A_k,Y_k$; aggregate $H=SS^\top$ and set client rates $\eta_k$ (\cref{eq:global-curvature,eq:spectral-rate}).
\State Initialize prompts $\theta$, client momenta, and head $B=0$.
\For{$u=1,\ldots,T_{\raw}$}
 \State Broadcast $\theta$; clients take one prompt SGD epoch.
 \State Upload prompts; server sets $\theta\gets K^{-1}\sum_k\theta_k$.
\EndFor
\For{$u=1,\ldots,T_{\evid}$}
 \State Broadcast $B$; each client starts from $B_k=B$.
 \State Each client takes $J$ steps with CP (\cref{eq:client-gradient,eq:preconditioned-update}).
 \State Upload heads; server sets $B\gets K^{-1}\sum_k B_k$.
\EndFor
\State Use pilot fits and $\mathcal V$ to select $C^*,\alpha^*,\delta^*$.
\State Fix selected settings; refit on trainval with recomputed fitting statistics.
\State Compute RPP and evidence logits for a new image.
\State Fuse probabilities and apply the global offset (\cref{eq:fusion,eq:calibration}).
\State \Return scores $z$ and labels $\hat y_c=\mathbf1[z_c\geq0]$.
\end{algorithmic}
\end{algorithm}

%% file: sec/experiments.tex
\section{Experiments}
\label{sec:experiments}

% Declare the large result tables early enough to preserve the intended page sequence.
\input{tables/cam_energy}
\input{tables/combined_comparison}

\input{tables/label_heterogeneity}

\subsection{Experimental setup}
\paragraph{Datasets and client partitions.}
VOC2007~\cite{everingham2010voc} has 20 categories, 5,011 trainval and 4,952 test images, with the official 2,501/2,510 train/validation split. Normalized visual features define the KMeans partitions; the inherited index $t\in\{10,20,40,60,80,100\}\%$ sets $K=t/5$ clients. Filtered COCO2014~\cite{lin2014coco} and NUS-WIDE~\cite{chua2009nus} subsets contain 13,548/6,366 and 14,212/9,606 fitting/test images with 80/81 labels. They use 8 clients at t10 and 80/81 at t100, retaining all fitting images.

\paragraph{Training and comparisons.}
We use frozen CLIP ViT-B/16. VOC prompt training uses batch size 32, cosine-decayed SGD starting at $10^{-3}$, momentum 0.9, weight decay $10^{-5}$, and asymmetric loss~\cite{ridnik2021asl} with score multiplier 400. All clients complete one local epoch per round, retaining momentum and input order, for 100 pilot and 100 full-data rounds. Prompts/normalization use float32; evidence fitting/statistics use float64. Clients run on one RTX PRO 6000 Blackwell without secure aggregation~\cite{bonawitz2017secure}. 

\paragraph{Metrics.}
We report mAP, class F1 (CF1), and overall F1 (OF1)~\cite{saito2015precision}. AP uses the non-interpolated precision--recall staircase; VOC difficult labels count as negative, and NUS-WIDE averages all 81 classes, assigning zero AP to classes without positives. For counts $T_c,F_c,N_c$, CF1 is $100L^{-1}\sum_c2T_c/\max(2T_c+F_c+N_c,1)$ and OF1 pools counts. Decisions use a zero logit threshold after offset. Values are percentages and gains percentage points.

\input{sec/problem_diagnosis}
\input{sec/core_ablation}

\subsection{Recognition across three benchmarks}
FedCAE leads in mAP, CF1, and OF1 at each setting (\cref{tab:combined-comparison}). At t100, its VOC/COCO/NUS-WIDE mAP margins over the strongest listed baseline are 4.91/6.21/5.59 points. VOC varies by 0.18 points across client counts; COCO and NUS-WIDE use equal-client CP.

\subsection{Recognition with heterogeneous label visibility}
With images, clients, and fitting/test splits fixed, we vary visible label sets $V_i$ using mean pairwise Jaccard distance
\begin{equation}
 H_{\rm label}=\frac{2}{K(K-1)}\sum_{i<j}
 \left(1-\frac{|V_i\cap V_j|}{|V_i\cup V_j|}\right).
 \label{eq:label-heterogeneity}
\end{equation}
Nested masks span shared ($H=0$) to disjoint ($H=1$) category sets, with invisible labels masked in the loss. Ten clients train for 100 rounds, sampling two per round for 20 local steps at batch size 32. FedCAE fuses the round-100 branches at $\alpha=0.6$ using full fitting-set moments; COCO and NUS-WIDE images contain at least five positive labels. Adapted baselines use fixed learning-rate multipliers and method-specific implementations. 

FedCAE leads at every visibility level (\cref{tab:label-heterogeneity}). At $H=1$, its VOC/COCO/NUS-WIDE mAP margins over the strongest baseline are \textbf{2.94/6.67/6.17 points}; COCO and NUS-WIDE gaps widen with disjointness on the test set.

\input{sec/cam_analysis}

%% file: tables/cam_energy.tex
% Generated by update_cam_energy.py from full-precision case tuples.
\begin{table}[t]
\centering
\caption{\textbf{Spatial evidence concentration in selected examples.} The 22 cases are selected for valid boxes and nonnegative energy change. Repeated categories denote distinct images. Values and gains are rounded independently.}
\label{tab:cam-energy}
\footnotesize
\renewcommand{\arraystretch}{0.85}
\setlength{\tabcolsep}{4pt}
\begin{tabular}{@{}lrrr@{}}
\toprule
Category & RPP (\%) & FedCAE (\%) & \textcolor{red}{\textbf{Gain (pp)}}\\
\midrule
Tennis racket & 15.52 & 57.27 & \textcolor{red}{\textbf{+41.75}}\\
Umbrella & 20.82 & 62.07 & \textcolor{red}{\textbf{+41.25}}\\
Bottle & 50.60 & 80.69 & \textcolor{red}{\textbf{+30.09}}\\
Sandwich & 45.37 & 75.29 & \textcolor{red}{\textbf{+29.91}}\\
Person & 21.80 & 49.69 & \textcolor{red}{\textbf{+27.89}}\\
Cat & 65.86 & 93.64 & \textcolor{red}{\textbf{+27.78}}\\
Laptop & 19.52 & 44.09 & \textcolor{red}{\textbf{+24.57}}\\
Suitcase & 38.91 & 63.18 & \textcolor{red}{\textbf{+24.27}}\\
Aeroplane & 22.76 & 46.09 & \textcolor{red}{\textbf{+23.33}}\\
Bus & 39.99 & 60.48 & \textcolor{red}{\textbf{+20.49}}\\
Skateboard & 41.26 & 60.04 & \textcolor{red}{\textbf{+18.78}}\\
Cake & 57.15 & 75.02 & \textcolor{red}{\textbf{+17.86}}\\
Cat & 51.45 & 66.51 & \textcolor{red}{\textbf{+15.06}}\\
Pizza & 72.99 & 83.79 & \textcolor{red}{\textbf{+10.80}}\\
Dog & 82.11 & 90.74 & \textcolor{red}{\textbf{+8.63}}\\
Bus & 85.75 & 92.41 & \textcolor{red}{\textbf{+6.67}}\\
Motorcycle & 47.51 & 53.56 & \textcolor{red}{\textbf{+6.05}}\\
Cow & 93.27 & 98.88 & \textcolor{red}{\textbf{+5.61}}\\
Dog & 52.86 & 54.93 & \textcolor{red}{\textbf{+2.07}}\\
Remote & 0.53 & 1.61 & \textcolor{red}{\textbf{+1.08}}\\
Banana & 30.22 & 30.46 & \textcolor{red}{\textbf{+0.24}}\\
Tie & 7.22 & 7.33 & \textcolor{red}{\textbf{+0.11}}\\
\bottomrule
\end{tabular}
\end{table}

%% file: tables/combined_comparison.tex
% Based on archived source metrics; Avg recomputed from displayed settings.
\begin{table*}[t]
\centering
\caption{\textbf{FedCAE leads the reported comparison across three benchmarks and six settings.} Values are mAP/CF1/OF1 percentages under the protocols described in the text. Avg is the arithmetic mean of the six displayed settings. Bold: FedCAE. Underline: strongest of the other 11 methods per column, including Avg. Red $\Delta$: FedCAE's gain over that value in percentage points, computed from the displayed entries.}
\label{tab:combined-comparison}
\comparisonTableStyle
\setlength{\tabcolsep}{0.70pt}
\textls[-50]{%
\begin{tabular*}{\textwidth}{@{\extracolsep{\fill}}ll*{7}{|rrr}}
\toprule
\multirow{2}{*}{Methods} & \multirow{2}{*}{Venue} & \multicolumn{3}{|c}{$t=10\%$} & \multicolumn{3}{|c}{$t=20\%$} & \multicolumn{3}{|c}{$t=40\%$} & \multicolumn{3}{|c}{$t=60\%$} & \multicolumn{3}{|c}{$t=80\%$} & \multicolumn{3}{|c}{$t=100\%$} & \multicolumn{3}{|c}{Avg}\\
\cmidrule(lr){3-5}\cmidrule(lr){6-8}\cmidrule(lr){9-11}\cmidrule(lr){12-14}\cmidrule(lr){15-17}\cmidrule(lr){18-20}\cmidrule(lr){21-23}
 &  & mAP & CF1 & OF1 & mAP & CF1 & OF1 & mAP & CF1 & OF1 & mAP & CF1 & OF1 & mAP & CF1 & OF1 & mAP & CF1 & OF1 & mAP & CF1 & OF1\\
\midrule
\multicolumn{23}{c}{\textbf{(a) VOC2007}}\\
\midrule
Fed-DualCoOp & NeurIPS'22 & 87.67 & 81.32 & 81.91 & 85.98 & 78.84 & 76.16 & 85.73 & 78.33 & 76.44 & 84.46 & 77.13 & 75.25 & 83.76 & 75.44 & 73.89 & 82.02 & 75.00 & 74.73 & 84.94 & 77.68 & 76.40\\
Fed-SCPNet & CVPR'23 & 83.37 & 78.74 & 77.86 & 81.15 & 74.68 & 76.05 & 80.03 & 74.05 & 74.09 & 79.89 & 66.04 & 73.45 & 76.51 & 74.29 & 71.13 & 76.48 & 74.06 & 70.64 & 79.57 & 73.64 & 73.87\\
Fed-MaPLe & CVPR'23 & 84.22 & 78.00 & 82.36 & 87.87 & 81.27 & 80.70 & 84.36 & 76.35 & 75.82 & 81.82 & 73.73 & 73.55 & 80.71 & 70.65 & 72.04 & 76.08 & 68.13 & 70.89 & 82.51 & 74.69 & 75.89\\
FedPGP & ICML'24 & 85.47 & 77.97 & 79.81 & 84.51 & 76.76 & 77.66 & 84.47 & 75.99 & 73.97 & 79.89 & 72.72 & 67.48 & 76.60 & 68.71 & 66.52 & 78.16 & 69.30 & 68.35 & 81.52 & 73.58 & 72.30\\
Fed-TCP & CVPR'24 & 81.56 & 76.02 & 79.23 & 81.15 & 72.41 & 79.50 & 80.65 & 78.93 & 80.44 & 77.32 & 78.38 & 78.89 & 76.50 & 76.64 & 73.50 & 76.42 & 71.52 & 76.48 & 78.93 & 75.65 & 78.01\\
FedTPG & ICLR'24 & 88.11 & 81.13 & 78.05 & 85.23 & 81.26 & 77.73 & 85.95 & 79.05 & 78.54 & 84.23 & 77.37 & 78.68 & 84.45 & 77.29 & 76.13 & 82.72 & 76.67 & 75.87 & 85.12 & 78.80 & 77.50\\
Fed-PosCoOp & WACV'25 & 87.42 & 80.67 & 79.51 & 84.71 & 82.77 & 77.86 & 82.53 & 80.90 & 76.97 & 81.65 & 80.31 & 76.43 & 80.71 & 80.17 & 75.79 & 79.90 & 78.26 & 75.08 & 82.82 & 80.51 & 76.94\\
FedAWA & CVPR'25 & 84.75 & 78.57 & 80.41 & 83.17 & 76.06 & 78.35 & 81.77 & 75.11 & 79.99 & 79.48 & 72.26 & 79.24 & 78.81 & 70.49 & 77.68 & 78.22 & 70.73 & 70.15 & 81.03 & 73.87 & 77.64\\
Fed-RAM & CVPR'25 & 88.05 & 81.50 & 81.98 & 86.24 & 81.27 & 80.70 & 85.50 & 79.74 & 80.01 & 85.68 & 79.24 & 78.90 & 85.53 & 79.56 & 72.84 & 83.04 & 77.00 & 68.99 & 85.67 & 79.72 & 77.24\\
FedMVP & ICCV'25 & 87.14 & 80.24 & 82.30 & 86.86 & 79.32 & 80.22 & 86.64 & 79.00 & 79.93 & 85.61 & 79.37 & 80.65 & 84.87 & 79.23 & 75.60 & 82.43 & 79.56 & 77.92 & 85.59 & 79.45 & 79.44\\
FedMPT & CVPR'26 & \underline{90.13} & \underline{84.33} & \underline{86.82} & \underline{90.12} & \underline{84.91} & \underline{83.23} & \underline{90.01} & \underline{84.42} & \underline{84.31} & \underline{90.00} & \underline{83.88} & \underline{84.56} & \underline{89.61} & \underline{83.72} & \underline{80.36} & \underline{87.19} & \underline{81.31} & \underline{82.43} & \underline{89.51} & \underline{83.76} & \underline{83.62}\\
\midrule
\rowcolor{black!5}
\textbf{\method} & \textbf{Ours} & \textbf{92.28} & \textbf{87.99} & \textbf{88.98} & \textbf{92.23} & \textbf{87.98} & \textbf{88.97} & \textbf{92.19} & \textbf{87.97} & \textbf{88.97} & \textbf{92.14} & \textbf{87.93} & \textbf{88.94} & \textbf{92.13} & \textbf{87.93} & \textbf{88.52} & \textbf{92.10} & \textbf{87.73} & \textbf{88.47} & \textbf{92.18} & \textbf{87.92} & \textbf{88.81}\\
\rowcolor{black!5}
\textcolor{red}{$\Delta vs. SOTA$} & -- & \textcolor{red}{\textbf{+2.15}} & \textcolor{red}{\textbf{+3.66}} & \textcolor{red}{\textbf{+2.16}} & \textcolor{red}{\textbf{+2.11}} & \textcolor{red}{\textbf{+3.07}} & \textcolor{red}{\textbf{+5.74}} & \textcolor{red}{\textbf{+2.18}} & \textcolor{red}{\textbf{+3.55}} & \textcolor{red}{\textbf{+4.66}} & \textcolor{red}{\textbf{+2.14}} & \textcolor{red}{\textbf{+4.05}} & \textcolor{red}{\textbf{+4.38}} & \textcolor{red}{\textbf{+2.52}} & \textcolor{red}{\textbf{+4.21}} & \textcolor{red}{\textbf{+8.16}} & \textcolor{red}{\textbf{+4.91}} & \textcolor{red}{\textbf{+6.42}} & \textcolor{red}{\textbf{+6.04}} & \textcolor{red}{\textbf{+2.67}} & \textcolor{red}{\textbf{+4.16}} & \textcolor{red}{\textbf{+5.19}}\\
\midrule
\multicolumn{23}{c}{\textbf{(b) COCO2014}}\\
\midrule
Fed-DualCoOp & NeurIPS'22 & 61.88 & 58.34 & 62.15 & 58.39 & 54.11 & 59.82 & 55.95 & 51.99 & 57.17 & 53.80 & 49.55 & 58.33 & 52.28 & 48.34 & 57.86 & 51.46 & 48.57 & 56.95 & 55.63 & 51.82 & 58.71\\
Fed-SCPNet & CVPR'23 & 60.96 & 57.96 & 59.70 & 57.68 & 52.91 & 57.45 & 53.72 & 53.09 & 53.50 & 50.10 & 50.73 & 55.36 & 48.40 & 48.84 & 45.61 & 46.67 & 45.22 & 47.75 & 52.92 & 51.46 & 53.23\\
Fed-MaPLe & CVPR'23 & 64.83 & 61.28 & 64.45 & 62.98 & 58.40 & 62.16 & 61.80 & 58.25 & 57.43 & 60.81 & 57.83 & 55.89 & 55.83 & 51.76 & 52.54 & 47.24 & 49.97 & 50.13 & 58.92 & 56.25 & 57.10\\
FedPGP & ICML'24 & 63.10 & 61.09 & 65.36 & 59.86 & 58.35 & 64.78 & 58.21 & 57.52 & 62.16 & 58.18 & 55.79 & 60.87 & 56.52 & 52.36 & 60.85 & 54.53 & 53.19 & 53.54 & 58.40 & 56.38 & 61.26\\
Fed-TCP & CVPR'24 & 62.66 & 61.50 & 67.16 & 62.79 & 57.46 & 62.69 & 61.77 & 53.16 & 60.13 & 60.07 & 52.46 & 57.72 & 59.99 & 52.93 & 55.78 & 57.22 & 47.75 & 53.56 & 60.75 & 54.21 & 59.51\\
FedTPG & ICLR'24 & 63.91 & 59.39 & 64.70 & 61.34 & 56.05 & 55.72 & 60.95 & 55.47 & 53.41 & 60.54 & 54.52 & 54.18 & 54.53 & 51.63 & 53.92 & 50.88 & 53.18 & 52.97 & 58.69 & 55.04 & 55.82\\
Fed-PosCoOp & WACV'25 & 63.28 & 58.69 & 62.57 & 59.94 & 55.71 & 60.91 & 55.88 & 50.41 & 60.13 & 53.23 & 49.58 & 59.37 & 50.95 & 50.03 & 58.04 & 50.02 & 48.06 & 56.09 & 55.55 & 52.08 & 59.52\\
FedAWA & CVPR'25 & 65.58 & 60.72 & 61.20 & 62.09 & 59.73 & 60.50 & 61.47 & 57.58 & 59.14 & 60.14 & 56.67 & 59.46 & 60.91 & 52.69 & 58.77 & 57.57 & 49.65 & 57.73 & 61.29 & 56.17 & 59.47\\
Fed-RAM & CVPR'25 & 66.06 & 60.98 & 62.89 & 63.08 & 57.97 & 64.45 & 59.97 & 57.97 & 64.45 & 60.85 & 56.95 & 62.73 & 60.88 & 53.00 & 56.25 & 55.64 & 50.37 & 55.04 & 61.08 & 56.21 & 60.97\\
FedMVP & ICCV'25 & 65.76 & 58.06 & 64.01 & 63.19 & 56.75 & 65.48 & 62.26 & 57.20 & 63.51 & 60.60 & 53.42 & 62.66 & 59.56 & 51.84 & 59.51 & 58.48 & 50.42 & 55.30 & 61.64 & 54.62 & 61.75\\
FedMPT & CVPR'26 & \underline{67.37} & \underline{62.88} & \underline{67.57} & \underline{65.91} & \underline{60.38} & \underline{67.11} & \underline{65.31} & \underline{59.10} & \underline{66.07} & \underline{63.86} & \underline{58.46} & \underline{64.32} & \underline{63.09} & \underline{57.19} & \underline{63.68} & \underline{62.37} & \underline{56.96} & \underline{62.80} & \underline{64.65} & \underline{59.16} & \underline{65.26}\\
\midrule
\rowcolor{black!5}
\textbf{\method} & \textbf{Ours} & \textbf{70.06} & \textbf{64.57} & \textbf{70.88} & \textbf{69.38} & \textbf{64.21} & \textbf{70.57} & \textbf{69.38} & \textbf{64.11} & \textbf{70.16} & \textbf{69.28} & \textbf{62.87} & \textbf{70.07} & \textbf{69.08} & \textbf{62.22} & \textbf{70.06} & \textbf{68.58} & \textbf{61.69} & \textbf{69.52} & \textbf{69.29} & \textbf{63.28} & \textbf{70.21}\\
\rowcolor{black!5}
\textcolor{red}{$\Delta vs. SOTA$} & -- & \textcolor{red}{\textbf{+2.69}} & \textcolor{red}{\textbf{+1.69}} & \textcolor{red}{\textbf{+3.31}} & \textcolor{red}{\textbf{+3.47}} & \textcolor{red}{\textbf{+3.83}} & \textcolor{red}{\textbf{+3.46}} & \textcolor{red}{\textbf{+4.07}} & \textcolor{red}{\textbf{+5.01}} & \textcolor{red}{\textbf{+4.09}} & \textcolor{red}{\textbf{+5.42}} & \textcolor{red}{\textbf{+4.41}} & \textcolor{red}{\textbf{+5.75}} & \textcolor{red}{\textbf{+5.99}} & \textcolor{red}{\textbf{+5.03}} & \textcolor{red}{\textbf{+6.38}} & \textcolor{red}{\textbf{+6.21}} & \textcolor{red}{\textbf{+4.73}} & \textcolor{red}{\textbf{+6.72}} & \textcolor{red}{\textbf{+4.64}} & \textcolor{red}{\textbf{+4.12}} & \textcolor{red}{\textbf{+4.95}}\\
\midrule
\multicolumn{23}{c}{\textbf{(c) NUS-WIDE}}\\
\midrule
Fed-DualCoOp & NeurIPS'22 & 51.02 & 45.89 & 69.00 & 49.97 & 44.36 & 65.30 & 46.25 & 41.62 & 67.02 & 42.69 & 37.11 & 66.10 & 40.65 & 35.69 & 60.28 & 39.40 & 34.54 & 59.04 & 45.00 & 39.87 & 64.46\\
Fed-SCPNet & CVPR'23 & 49.56 & 42.11 & 65.63 & 47.61 & 39.98 & 59.46 & 43.31 & 40.92 & 62.04 & 39.28 & 36.51 & 60.45 & 38.61 & 39.98 & 58.46 & 38.49 & 39.02 & 53.23 & 42.81 & 39.75 & 59.88\\
Fed-MaPLe & CVPR'23 & 54.78 & 46.69 & 72.32 & 53.68 & 42.13 & 71.12 & 51.34 & 40.69 & 73.32 & 51.62 & 43.40 & 72.53 & 50.98 & 43.68 & 72.70 & 51.20 & 40.99 & 70.59 & 52.27 & 42.93 & 72.10\\
FedPGP & ICML'24 & 55.92 & 46.48 & 75.91 & 53.41 & 43.27 & 75.28 & 53.78 & 47.07 & 72.56 & 49.64 & 44.82 & 72.79 & 48.45 & 42.58 & 72.47 & 43.20 & 42.72 & 71.73 & 50.73 & 44.49 & 73.46\\
Fed-TCP & CVPR'24 & 54.46 & 48.23 & 70.42 & 51.93 & 46.57 & 70.20 & 50.91 & 45.65 & 69.96 & 48.28 & 42.47 & 65.44 & 47.20 & 41.75 & 66.80 & 48.89 & 40.50 & 63.17 & 50.28 & 44.20 & 67.67\\
FedTPG & ICLR'24 & 53.01 & 50.69 & 73.32 & 52.78 & 47.66 & 72.50 & 50.00 & 46.72 & 69.52 & 50.40 & 44.21 & 70.47 & 49.92 & 43.89 & 67.10 & 49.46 & 42.55 & 65.46 & 50.93 & 45.95 & 69.73\\
Fed-PosCoOp & WACV'25 & 52.88 & 47.96 & 70.38 & 50.64 & 45.89 & 70.20 & 48.77 & 42.69 & 68.66 & 42.39 & 39.15 & 68.04 & 40.62 & 35.12 & 64.33 & 40.08 & 32.76 & 60.11 & 45.90 & 40.60 & 66.95\\
FedAWA & CVPR'25 & 54.67 & 47.61 & 74.51 & 53.91 & 45.52 & 70.33 & 50.40 & 43.74 & 71.60 & 52.87 & 43.22 & 71.51 & 52.75 & 43.02 & 66.89 & 50.71 & 41.13 & 66.53 & 52.55 & 44.04 & 70.23\\
Fed-RAM & CVPR'25 & 56.35 & 48.89 & 76.07 & 54.05 & 47.89 & 76.40 & 53.51 & 45.69 & 74.33 & 52.25 & 40.69 & 74.38 & 52.61 & 42.12 & 72.98 & 51.20 & 40.69 & 70.35 & 53.33 & 44.33 & 74.09\\
FedMVP & ICCV'25 & 53.20 & 48.37 & 77.80 & 53.32 & 46.39 & 77.10 & 51.90 & 45.21 & 75.14 & 52.98 & 43.43 & 75.02 & 51.33 & 42.79 & 74.55 & 51.08 & 40.16 & 72.90 & 52.30 & 44.39 & 75.42\\
FedMPT & CVPR'26 & \underline{58.36} & \underline{51.56} & \underline{78.98} & \underline{57.27} & \underline{49.29} & \underline{77.93} & \underline{57.03} & \underline{48.14} & \underline{76.73} & \underline{56.52} & \underline{46.88} & \underline{76.94} & \underline{56.08} & \underline{45.73} & \underline{76.60} & \underline{54.87} & \underline{45.03} & \underline{76.81} & \underline{56.69} & \underline{47.77} & \underline{77.33}\\
\midrule
\rowcolor{black!5}
\textbf{\method} & \textbf{Ours} & \textbf{61.63} & \textbf{57.22} & \textbf{79.65} & \textbf{61.59} & \textbf{56.99} & \textbf{79.62} & \textbf{61.50} & \textbf{56.79} & \textbf{79.44} & \textbf{60.99} & \textbf{56.26} & \textbf{79.18} & \textbf{60.68} & \textbf{56.21} & \textbf{78.97} & \textbf{60.46} & \textbf{55.84} & \textbf{78.68} & \textbf{61.14} & \textbf{56.55} & \textbf{79.26}\\
\rowcolor{black!5}
\textcolor{red}{$\Delta vs. SOTA$ } & -- & \textcolor{red}{\textbf{+3.27}} & \textcolor{red}{\textbf{+5.66}} & \textcolor{red}{\textbf{+0.67}} & \textcolor{red}{\textbf{+4.32}} & \textcolor{red}{\textbf{+7.70}} & \textcolor{red}{\textbf{+1.69}} & \textcolor{red}{\textbf{+4.47}} & \textcolor{red}{\textbf{+8.65}} & \textcolor{red}{\textbf{+2.71}} & \textcolor{red}{\textbf{+4.47}} & \textcolor{red}{\textbf{+9.38}} & \textcolor{red}{\textbf{+2.24}} & \textcolor{red}{\textbf{+4.60}} & \textcolor{red}{\textbf{+10.48}} & \textcolor{red}{\textbf{+2.37}} & \textcolor{red}{\textbf{+5.59}} & \textcolor{red}{\textbf{+10.81}} & \textcolor{red}{\textbf{+1.87}} & \textcolor{red}{\textbf{+4.45}} & \textcolor{red}{\textbf{+8.78}} & \textcolor{red}{\textbf{+1.93}}\\
\bottomrule
\end{tabular*}%
}
\end{table*}

%% file: tables/label_heterogeneity.tex
% Initially generated by update_label_visibility_table.py; manual updates below will be overwritten if regenerated.
\begin{table*}[t]
\centering
\caption{\textbf{Test results under heterogeneous label visibility.} Actual $H_{\rm label}$ values range from shared ($H=0$) to disjoint ($H=1$) client-visible category sets. Entries are test-set percentages. FedCAE uses probability fusion with $\alpha=0.6$. Underline: strongest of the other 11 methods per column. Red $\Delta$: FedCAE's gain over that value in percentage points. Avg is the arithmetic mean of the five displayed settings.}
\label{tab:label-heterogeneity}
\comparisonTableStyle
\renewcommand{\arraystretch}{1.13}
\setlength{\tabcolsep}{0.8pt}
\textls[-50]{%
\begin{tabular*}{\textwidth}{@{\extracolsep{\fill}}l*{6}{|rrr}}
\toprule
\multirow{2}{*}{Methods} & \multicolumn{3}{|c}{$H=0.000$} & \multicolumn{3}{|c}{$H=0.250$} & \multicolumn{3}{|c}{$H=0.500$} & \multicolumn{3}{|c}{$H=0.750$} & \multicolumn{3}{|c}{$H=1.000$} & \multicolumn{3}{|c}{Avg}\\
\cmidrule(lr){2-4}\cmidrule(lr){5-7}\cmidrule(lr){8-10}\cmidrule(lr){11-13}\cmidrule(lr){14-16}\cmidrule(lr){17-19}
 & mAP & CF1 & OF1 & mAP & CF1 & OF1 & mAP & CF1 & OF1 & mAP & CF1 & OF1 & mAP & CF1 & OF1 & mAP & CF1 & OF1\\
\midrule
\multicolumn{19}{c}{\textbf{(a) VOC2007}}\\
\midrule
Fed-DualCoOp & 90.12 & 84.45 & 85.44 & 89.48 & 83.55 & 84.68 & 89.31 & 83.69 & 84.39 & 87.79 & 81.72 & 83.10 & 84.91 & 78.20 & 79.65 & 88.32 & 82.32 & 83.45\\
Fed-SCPNet & 80.91 & 74.98 & 74.11 & 79.95 & 74.75 & 73.22 & 77.82 & 72.17 & 71.02 & 70.62 & 63.72 & 59.36 & 77.14 & 66.80 & 62.59 & 77.29 & 70.48 & 68.06\\
Fed-MaPLe & \underline{92.66} & \underline{88.54} & 87.43 & \underline{91.87} & \underline{87.96} & 87.44 & \underline{91.39} & \underline{87.81} & 87.88 & \underline{90.28} & 85.57 & \underline{87.61} & 87.77 & \underline{82.09} & \underline{84.46} & \underline{90.79} & \underline{86.39} & \underline{86.96}\\
FedPGP & 87.96 & 83.08 & 85.71 & 85.41 & 80.75 & 84.26 & 80.39 & 76.10 & 78.98 & 81.38 & 74.78 & 77.43 & 84.80 & 77.06 & 76.40 & 83.99 & 78.35 & 80.56\\
Fed-TCP & 86.27 & 81.13 & 83.49 & 85.78 & 80.60 & 83.26 & 84.69 & 79.50 & 81.41 & 83.46 & 78.53 & 78.88 & 79.59 & 72.52 & 69.96 & 83.96 & 78.46 & 79.40\\
FedTPG & 86.33 & 79.44 & 81.25 & 85.92 & 79.80 & 81.68 & 86.25 & 80.49 & 81.62 & 84.85 & 78.95 & 79.97 & 81.20 & 73.47 & 74.54 & 84.91 & 78.43 & 79.81\\
Fed-PosCoOp & 80.90 & 76.83 & 70.98 & 78.86 & 71.53 & 69.87 & 74.92 & 69.59 & 66.99 & 72.57 & 67.07 & 65.37 & 70.93 & 66.99 & 64.77 & 75.64 & 70.40 & 67.60\\
FedAWA & 88.52 & 82.76 & 83.64 & 87.75 & 82.02 & 83.78 & 87.35 & 81.82 & 82.71 & 86.86 & 81.11 & 81.56 & 81.45 & 75.53 & 73.62 & 86.39 & 80.65 & 81.06\\
Fed-RAM & 90.16 & 86.36 & \underline{89.01} & 90.31 & 86.29 & \underline{89.61} & 90.01 & 86.10 & \underline{89.05} & 89.67 & \underline{85.68} & 87.07 & \underline{87.79} & 80.65 & 79.75 & 89.59 & 85.02 & 86.90\\
FedMVP & 81.93 & 74.94 & 73.62 & 81.88 & 74.22 & 73.18 & 81.52 & 73.42 & 71.14 & 80.79 & 72.85 & 69.49 & 78.29 & 69.36 & 64.65 & 80.88 & 72.96 & 70.42\\
FedMPT & 84.41 & 77.52 & 78.01 & 83.93 & 77.07 & 77.13 & 83.24 & 76.21 & 76.03 & 81.58 & 73.58 & 73.34 & 78.70 & 71.12 & 70.83 & 82.37 & 75.10 & 75.07\\
\midrule
\rowcolor{black!5}
\textbf{FedCAE} & \textbf{93.58} & \textbf{89.11} & \textbf{90.44} & \textbf{93.61} & \textbf{89.04} & \textbf{90.40} & \textbf{93.53} & \textbf{88.81} & \textbf{89.36} & \textbf{93.22} & \textbf{88.46} & \textbf{88.87} & \textbf{90.73} & \textbf{83.65} & \textbf{84.48} & \textbf{92.93} & \textbf{87.81} & \textbf{88.71}\\
\rowcolor{black!5}
\textcolor{red}{$\Delta vs. SOTA$} & \textcolor{red}{\textbf{+0.92}} & \textcolor{red}{\textbf{+0.57}} & \textcolor{red}{\textbf{+1.43}} & \textcolor{red}{\textbf{+1.74}} & \textcolor{red}{\textbf{+1.08}} & \textcolor{red}{\textbf{+0.79}} & \textcolor{red}{\textbf{+2.14}} & \textcolor{red}{\textbf{+1.00}} & \textcolor{red}{\textbf{+0.31}} & \textcolor{red}{\textbf{+2.94}} & \textcolor{red}{\textbf{+2.78}} & \textcolor{red}{\textbf{+1.26}} & \textcolor{red}{\textbf{+2.94}} & \textcolor{red}{\textbf{+1.56}} & \textcolor{red}{\textbf{+0.02}} & \textcolor{red}{\textbf{+2.14}} & \textcolor{red}{\textbf{+1.42}} & \textcolor{red}{\textbf{+1.75}}\\
\midrule
\multicolumn{19}{c}{\textbf{(b) COCO2014}}\\
\midrule
Fed-DualCoOp & 61.20 & 57.15 & 66.88 & 61.11 & 57.15 & 66.90 & 60.54 & 56.36 & 66.43 & 59.75 & 55.98 & 66.02 & 56.92 & 54.59 & 62.91 & 59.90 & 56.25 & 65.83\\
Fed-SCPNet & 50.53 & 47.75 & 52.03 & 49.20 & 45.83 & 49.17 & 47.12 & 45.38 & 47.69 & 46.73 & 44.11 & 47.16 & 37.35 & 32.68 & 31.59 & 46.19 & 43.15 & 45.53\\
Fed-MaPLe & \underline{67.63} & 61.45 & 66.09 & \underline{67.83} & \underline{64.44} & 66.12 & \underline{67.35} & \underline{64.33} & \underline{70.14} & \underline{65.56} & \underline{62.44} & \underline{69.32} & 58.30 & 56.41 & \underline{63.09} & \underline{65.33} & \underline{61.81} & 66.95\\
FedPGP & 58.69 & 56.87 & 62.94 & 56.40 & 54.18 & 62.18 & 49.82 & 49.21 & 59.93 & 46.06 & 45.44 & 57.23 & 47.86 & 45.42 & 52.51 & 51.77 & 50.22 & 58.96\\
Fed-TCP & 59.64 & 56.72 & 63.17 & 59.09 & 56.30 & 62.52 & 58.32 & 55.63 & 61.58 & 56.61 & 53.28 & 59.95 & 52.69 & 48.29 & 53.26 & 57.27 & 54.04 & 60.10\\
FedTPG & 56.80 & 54.10 & 63.13 & 56.73 & 54.40 & 63.01 & 56.23 & 54.16 & 63.33 & 55.12 & 52.75 & 62.08 & 54.40 & 52.81 & 60.86 & 55.86 & 53.64 & 62.48\\
Fed-PosCoOp & 44.28 & 34.65 & 40.70 & 44.09 & 36.86 & 41.18 & 39.96 & 33.54 & 41.56 & 37.87 & 33.14 & 42.70 & 38.26 & 33.11 & 40.78 & 40.89 & 34.26 & 41.38\\
FedAWA & 58.27 & 56.05 & 64.57 & 58.01 & 55.91 & 63.77 & 57.30 & 54.73 & 63.67 & 56.52 & 54.10 & 63.00 & 54.43 & 51.61 & 60.23 & 56.91 & 54.48 & 63.05\\
Fed-RAM & 64.72 & \underline{64.75} & \underline{70.80} & 64.29 & 60.49 & \underline{70.66} & 64.84 & 61.77 & 66.29 & 63.60 & 60.37 & 66.24 & \underline{60.95} & \underline{58.65} & 62.79 & 63.68 & 61.21 & \underline{67.36}\\
FedMVP & 52.37 & 45.07 & 46.21 & 52.24 & 43.34 & 46.52 & 52.02 & 43.20 & 45.38 & 51.50 & 41.77 & 43.95 & 50.35 & 40.77 & 39.95 & 51.70 & 42.83 & 44.40\\
FedMPT & 53.59 & 48.34 & 60.62 & 53.10 & 48.06 & 60.34 & 52.99 & 47.18 & 60.14 & 52.99 & 45.88 & 59.76 & 50.31 & 42.13 & 56.37 & 52.60 & 46.32 & 59.45\\
\midrule
\rowcolor{black!5}
\textbf{FedCAE} & \textbf{69.42} & \textbf{64.77} & \textbf{70.85} & \textbf{69.91} & \textbf{65.10} & \textbf{71.01} & \textbf{69.95} & \textbf{65.18} & \textbf{70.68} & \textbf{69.74} & \textbf{64.61} & \textbf{69.99} & \textbf{67.62} & \textbf{61.72} & \textbf{65.53} & \textbf{69.33} & \textbf{64.28} & \textbf{69.61}\\
\rowcolor{black!5}
\textcolor{red}{$\Delta vs. SOTA$} & \textcolor{red}{\textbf{+1.79}} & \textcolor{red}{\textbf{+0.02}} & \textcolor{red}{\textbf{+0.05}} & \textcolor{red}{\textbf{+2.08}} & \textcolor{red}{\textbf{+0.66}} & \textcolor{red}{\textbf{+0.35}} & \textcolor{red}{\textbf{+2.60}} & \textcolor{red}{\textbf{+0.85}} & \textcolor{red}{\textbf{+0.54}} & \textcolor{red}{\textbf{+4.18}} & \textcolor{red}{\textbf{+2.17}} & \textcolor{red}{\textbf{+0.67}} & \textcolor{red}{\textbf{+6.67}} & \textcolor{red}{\textbf{+3.07}} & \textcolor{red}{\textbf{+2.44}} & \textcolor{red}{\textbf{+4.00}} & \textcolor{red}{\textbf{+2.47}} & \textcolor{red}{\textbf{+2.25}}\\
\midrule
\multicolumn{19}{c}{\textbf{(c) NUS-WIDE}}\\
\midrule
Fed-DualCoOp & 57.70 & 54.51 & 77.15 & 59.14 & 54.18 & 77.48 & 57.31 & 51.60 & 77.70 & 57.53 & 50.85 & 76.82 & 54.34 & 49.33 & 74.80 & 57.20 & 52.09 & 76.79\\
Fed-SCPNet & 55.79 & 49.92 & 72.77 & 55.43 & 50.13 & 72.86 & 55.42 & 50.55 & 72.22 & 56.00 & 50.47 & 70.98 & 53.82 & 39.78 & 57.61 & 55.29 & 48.17 & 69.29\\
Fed-MaPLe & \underline{64.75} & \underline{56.67} & 77.23 & \underline{64.49} & 55.72 & 77.85 & \underline{64.24} & 56.64 & 77.71 & \underline{62.98} & 56.46 & 77.64 & \underline{60.29} & \underline{58.04} & \underline{76.00} & \underline{63.35} & 56.71 & 77.29\\
FedPGP & 48.91 & 48.18 & 73.35 & 45.65 & 44.05 & 72.78 & 48.58 & 46.56 & 73.67 & 52.41 & 50.24 & 72.93 & 48.06 & 41.38 & 66.15 & 48.72 & 46.08 & 71.78\\
Fed-TCP & 58.98 & 54.40 & 75.60 & 58.95 & 53.88 & 75.21 & 58.52 & 53.30 & 74.22 & 57.71 & 51.46 & 72.70 & 55.72 & 45.48 & 66.28 & 57.98 & 51.70 & 72.80\\
FedTPG & 49.52 & 48.43 & 73.88 & 50.06 & 48.19 & 73.88 & 49.87 & 46.16 & 74.20 & 50.52 & 47.59 & 73.55 & 46.19 & 41.84 & 70.92 & 49.23 & 46.44 & 73.29\\
Fed-PosCoOp & 38.27 & 30.12 & 46.31 & 40.87 & 35.07 & 55.81 & 35.58 & 26.09 & 53.97 & 34.99 & 28.50 & 54.36 & 34.66 & 31.04 & 55.01 & 36.87 & 30.16 & 53.09\\
FedAWA & 55.23 & 51.45 & 75.95 & 53.90 & 50.82 & 75.54 & 54.42 & 50.79 & 75.33 & 52.24 & 48.42 & 74.78 & 48.85 & 46.53 & 71.14 & 52.93 & 49.60 & 74.55\\
Fed-RAM & 61.49 & 56.60 & \underline{78.36} & 60.30 & \underline{57.67} & \underline{78.17} & 60.67 & \underline{58.57} & \underline{77.99} & 61.14 & \underline{58.62} & \underline{78.70} & 58.54 & 53.30 & 74.91 & 60.43 & \underline{56.95} & \underline{77.63}\\
FedMVP & 55.39 & 43.83 & 60.10 & 55.41 & 43.57 & 59.64 & 55.07 & 42.43 & 57.75 & 54.65 & 41.89 & 52.71 & 53.36 & 38.83 & 44.99 & 54.78 & 42.11 & 55.04\\
FedMPT & 53.43 & 41.63 & 72.72 & 52.54 & 42.88 & 72.25 & 50.63 & 40.52 & 72.47 & 49.76 & 39.38 & 71.96 & 46.32 & 34.88 & 66.54 & 50.54 & 39.86 & 71.19\\
\midrule
\rowcolor{black!5}
\textbf{FedCAE} & \textbf{64.86} & \textbf{62.93} & \textbf{79.23} & \textbf{64.85} & \textbf{61.64} & \textbf{80.11} & \textbf{65.41} & \textbf{60.95} & \textbf{79.57} & \textbf{66.53} & \textbf{58.75} & \textbf{79.07} & \textbf{66.46} & \textbf{60.74} & \textbf{78.90} & \textbf{65.62} & \textbf{61.00} & \textbf{79.38}\\
\rowcolor{black!5}
\textcolor{red}{$\Delta vs. SOTA$} & \textcolor{red}{\textbf{+0.11}} & \textcolor{red}{\textbf{+6.26}} & \textcolor{red}{\textbf{+0.87}} & \textcolor{red}{\textbf{+0.36}} & \textcolor{red}{\textbf{+3.97}} & \textcolor{red}{\textbf{+1.94}} & \textcolor{red}{\textbf{+1.17}} & \textcolor{red}{\textbf{+2.38}} & \textcolor{red}{\textbf{+1.58}} & \textcolor{red}{\textbf{+3.55}} & \textcolor{red}{\textbf{+0.13}} & \textcolor{red}{\textbf{+0.37}} & \textcolor{red}{\textbf{+6.17}} & \textcolor{red}{\textbf{+2.70}} & \textcolor{red}{\textbf{+2.90}} & \textcolor{red}{\textbf{+2.27}} & \textcolor{red}{\textbf{+4.05}} & \textcolor{red}{\textbf{+1.75}}\\
\bottomrule
\end{tabular*}%
}
\end{table*}

%% file: sec/problem_diagnosis.tex
\subsection{Curvature diagnostics}
\label{sec:problem-diagnosis}
At zero initialization, the equal-client Hessian $Q_0=K^{-1}\sum_kM_k$ has standardized condition numbers $\kappa(Q_0)=313.03/828.03/831.30$ on VOC/COCO/NUS-WIDE ($\kappa$: extreme-eigenvalue ratio), motivating CP's correction of feature correlations.

%% file: sec/core_ablation.tex
\subsection{CP makes evidence learning more effective}
\label{sec:core-ablation}
CP and the identity-metric control match objective, initialization, partitions, regularization, 100 rounds, and five local steps per round; spectral rates are metric-specific. CP reduces the transformed initial condition number $\kappa(S^{-1}Q_0S^{-\top})$ to \textbf{1.35/3.12/2.06} and reaches the control's round-100 objective within \textbf{7/10/10 rounds} on VOC/COCO/NUS-WIDE. Both objective and gradient norms are lower at round 100.

With regularization and outputs fixed, CP improves COCO mAP by \textbf{5.27/9.56 points} and NUS-WIDE by \textbf{4.50/8.36 points} at t10/t100. 

Across five fixed-configuration comparisons, standardization contributes 1.31--14.27 mAP points and weight regularization 0.03--2.35 points.

%% file: sec/cam_analysis.tex
\subsection{Evidence concentrates category responses}
\label{sec:cam-analysis}
We compare same-checkpoint category responses in \cref{fig:cam-nine-cases} using Grad-CAM~\cite{zhou2016cam,selvaraju2017gradcam} at the final transformer's pre-attention normalization. Evidence maps differentiate evidence scores, and fused maps combine signed responses from both encodings before ReLU. Inputs share transforms, and maps are normalized independently.

For a nonnegative map $M$ and the union $B$ of target-category boxes in the input crop, we measure the fraction of activation inside those boxes:
\begin{equation}
 E(M,B)=100\,\frac{\sum_{p\in B}M(p)}{\sum_pM(p)}.
 \label{eq:cam-box-energy}
\end{equation}
Training uses image-level labels; boxes are used only for analysis. The 22 selected cases in \cref{tab:cam-energy} have valid boxes and nonnegative energy changes. Their activation increasingly concentrates inside target regions.

%% file: sec/ablation_studies.tex
\section{Ablation Studies and Discussions}
\label{sec:ablation-studies}

\begin{figure}[!t]
\centering
\includegraphics[width=.98\columnwidth]{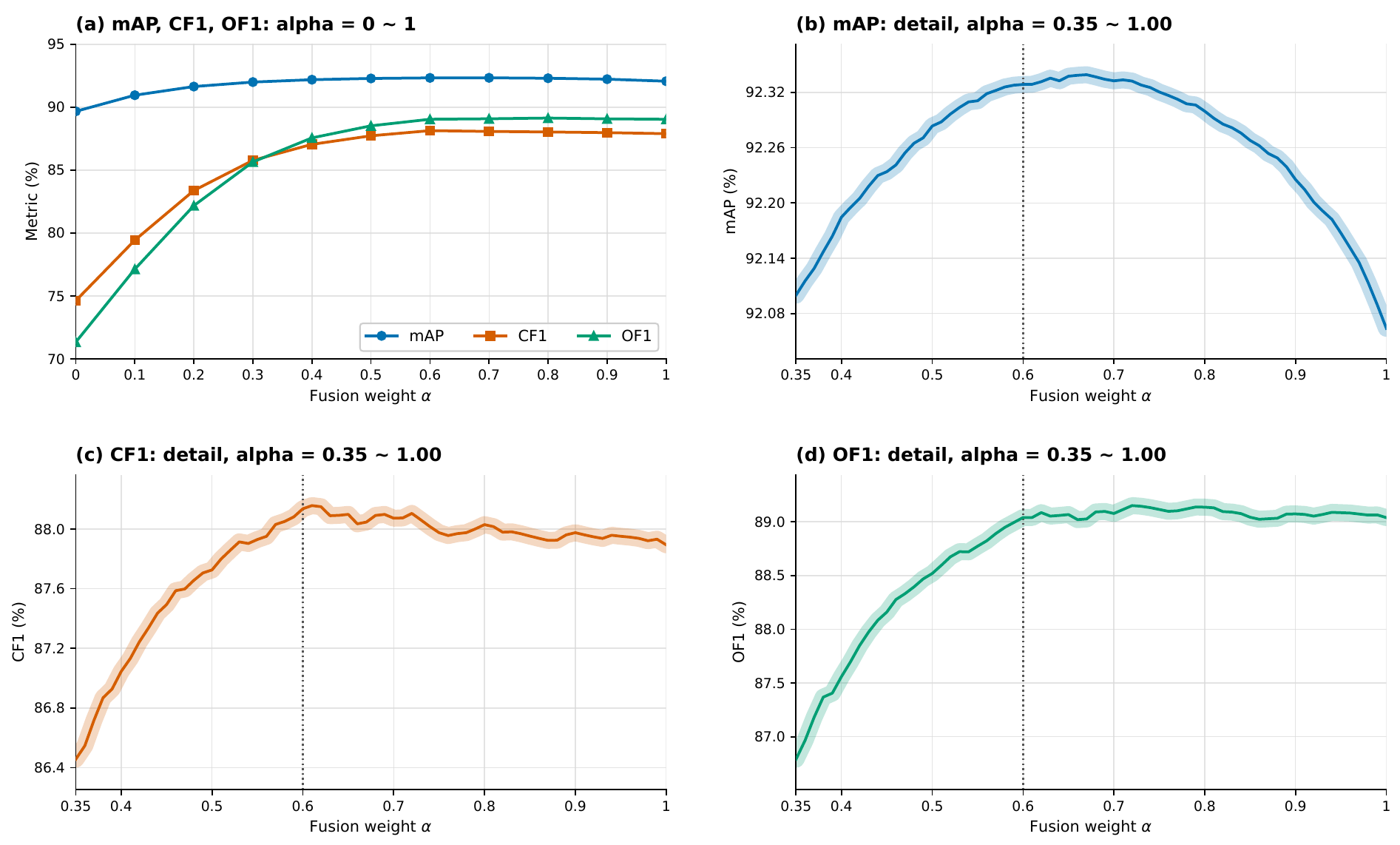}
\caption{\textbf{Sensitivity to the fusion weight $\alpha$.} Test metrics at a fixed logit offset of $0.5$. Panel (a) uses a $0.1$ reporting grid; panels (b)--(d) detail $\alpha\in[0.35,1]$. The dotted line marks $\alpha=0.6$; shading is a visual guide.}
\label{fig:fusion-sensitivity}
\vspace{4pt}
\input{tables/voc_component_ablation}
\end{figure}

\paragraph{Fusion weight.}
\label{sec:fusion-sensitivity}
The sweep in \cref{fig:fusion-sensitivity} identifies $\alpha=0.6$ as the preferred operating point: mAP is near its maximum, while CF1 and OF1 have largely reached a plateau. Beyond this point, CF1 and OF1 change little, whereas mAP declines at larger evidence weights.

The distinction between ranking and thresholded decisions explains why the metrics need to be considered together. mAP measures the ordering of positive and negative images within each category, whereas CF1 and OF1 use binary predictions at the chosen threshold. With the logit offset fixed throughout the sweep, changes in fused probabilities can alter rankings without substantially changing thresholded decisions. A stable F1 score therefore need not imply that the underlying probability ordering is equally stable. Here, increasing $\alpha$ beyond $0.6$ offers little F1 benefit while reducing ranking quality at larger weights. This supports retaining contributions from both predictors at the selected operating point.

\paragraph{Evidence and CP.}
\Cref{tab:component-ablation} isolates the contributions of the evidence branch and CP. Removing evidence reduces mAP, CF1, and OF1 by \textbf{2.61}, \textbf{2.82}, and \textbf{2.83} points, respectively. Removing CP while retaining both predictors causes larger drops of \textbf{5.27}, \textbf{5.12}, and \textbf{4.01} points. The larger degradation across all three metrics highlights CP's role in making the evidence branch effective under the evaluated training budget.

These removals probe distinct parts of the design. Disabling evidence removes the independently supervised visual decision function from the prediction, and CP then has no active evidence update to precondition. Disabling CP preserves that decision function but removes the shared curvature correction used during its optimization. The latter comparison links the benefit to how the classifier is learned, beyond the presence of an additional branch. As derived in \cref{sec:curvature}, the shared metric accounts for cross-feature correlations, while client-specific spectral steps accommodate local curvature. The component results are consistent with the importance of this geometry under a finite training budget.

% Keep the sensitivity figure and component table together before the conclusion.
\setlength{\textfloatsep}{8pt plus 2pt minus 2pt}

%% file: tables/voc_component_ablation.tex
% Transcribed from the user-supplied screenshot, 2026-11-15.
% This component series is distinct from the archived L-BFGS main outputs
% and from the matched CP/identity FedAvg study. Do not overwrite either.
\begin{minipage}{\columnwidth}
\centering
\captionof{table}{\textbf{Component ablations of the evidence branch and CP.} Values are percentages; red values show point changes from the full row. CP is inactive when evidence is disabled.}
\label{tab:component-ablation}
\begingroup
\footnotesize
\setlength{\tabcolsep}{2.5pt}
\renewcommand{\arraystretch}{1.20}
\begin{tabular*}{\columnwidth}{@{\extracolsep{\fill}}cccrrr@{}}
\toprule
RPP & Evidence & CP & mAP & CF1 & OF1\\
\midrule
$\checkmark$ & $\checkmark$ & $\checkmark$ & \textbf{92.28} & \textbf{87.73} & \textbf{88.52}\\
$\checkmark$ & & $\checkmark$ & 89.67 {\textcolor{red}{(-2.61)}} & 84.91 {\textcolor{red}{(-2.82)}} & 85.69 {\textcolor{red}{(-2.83)}}\\
$\checkmark$ & $\checkmark$ & & 87.01 {\textcolor{red}{(-5.27)}} & 82.61 {\textcolor{red}{(-5.12)}} & 84.51 {\textcolor{red}{(-4.01)}}\\
\bottomrule
\end{tabular*}
\endgroup
\end{minipage}

%% file: sec/discussion.tex
\section{Conclusion}
\label{sec:conclusion}
\method{}, a robust approach for federated multi-label recognition that complements prompt-based predictors with an independently supervised evidence branch is proposed. By introducing a reusable CP, \method{} overcomes optimization bottlenecks under heterogeneous client distributions. Extensive experiments show that the predictive capacity of the evidence head and the optimization gains from CP directly translate to state-of-the-art recognition performance. Future efforts will explore unified benchmarking protocols and broader label-visibility diagnostics.

%% file: sec/X_suppl.tex
\clearpage
\renewcommand{\thesection}{\Alph{section}}
\renewcommand{\thesubsection}{\thesection.\arabic{subsection}}
\renewcommand{\theequation}{\arabic{equation}}
\renewcommand{\theHsection}{supp.\Alph{section}}
\renewcommand{\theHequation}{supp.\arabic{equation}}
\setcounter{section}{0}
\setcounter{equation}{13}
\setcounter{figure}{5}
\renewcommand{\thefigure}{\arabic{figure}}
\setcounter{table}{4}

\section{Supplementary method details}
\label{sec:supp-method}

This section details the notation, feature-processing choices, evidence objective, and curvature calculation underlying FedCAE. The evidence branch uses the same frozen visual encoder as the raw prompt predictor and trains a separate image-supervised classifier. The two branches have distinct training objectives and are combined by probability-level inference fusion.

\subsection{Notation and Full Pipeline}
\label{sec:notation-pipeline}

Let $K$ denote the number of clients, $L$ the number of labels, $d$ the visual feature dimension, and $\mathcal D_k=\{(x_{ki},y_{ki})\}_{i=1}^{n_k}$ the fitting data at client $k$. Here $y_{ki}\in\{0,1\}^{L}$, $N=\sum_{k=1}^{K}n_k$, and $\omega_k\geq0$ with $\sum_k\omega_k=1$ are the client aggregation weights. In the equal-client configuration, $\omega_k=1/K$; in the sample-weighted configuration, $\omega_k=n_k/N$. A frozen vision-language backbone maps each image to a visual representation, while a prompt predictor with trainable prompt parameters $\theta$ returns raw category logits $r_\theta(x)\in\mathbb R^L$.

FedCAE has three computational stages. First, clients optimize the prompt branch using their prescribed local prompt objective, with server aggregation after each communication round, producing the raw prompt predictor parameterized by $\theta$. Second, each client extracts frozen, unprompted visual features for its fitting images and participates in training a linear evidence head $B\in\mathbb R^{(d+1)\times L}$. The prompt objective updates $\theta$, while the evidence objective updates $B$. A shared curvature matrix is computed once from the fitting features, and its factorization is reused in every local evidence update. Third, validation predictions select the evidence regularization level $C$, the fusion coefficient $\alpha$, and a global offset $\delta$. The selected configuration is fixed before the prescribed refit, and inference combines the two branches as detailed in \cref{sec:feature-evidence}.

For a $q$-dimensional vector $a$, $a_{:c}$ denotes column $c$ of a matrix, $\operatorname{vec}(\cdot)$ stacks columns, $\odot$ denotes elementwise multiplication, and $\oslash$ denotes elementwise division. For symmetric matrices, $P\preceq Q$ means that $Q-P$ is positive semidefinite. We use $\|X\|_F^2=\operatorname{tr}(X^\top X)$, and use the spectral norm $\|X\|_2$ for operator bounds. The sigmoid is $\sigma(q)=(1+\exp(-q))^{-1}$, applied elementwise to vectors or matrices.

\subsection{Feature Processing and Evidence Objective}
\label{sec:feature-evidence}

Let $h(x)\in\mathbb R^d$ be the frozen, unprompted CLS representation. The cached representation is stored in half precision and promoted by $Q_{16}$ to float32 for subsequent computations. Each feature is normalized per image.
\begin{equation}
 u_{ki}=\frac{Q_{16}(h(x_{ki}))}{\|Q_{16}(h(x_{ki}))\|_2},
 \qquad \|Q_{16}(h(x_{ki}))\|_2>0.
 \label{eq:supp-feature-normalization}
\end{equation}
Fitting images define the feature moments; validation and test images reuse the resulting statistics. Let $n_k$ denote the number of fitting images contributing visual features at client $k$, so $N=\sum_k n_k$. The pooled mean and population variance are
\begin{align}
 \mu&=\frac{1}{N}\sum_{k=1}^{K}\sum_{i=1}^{n_k}u_{ki},
 \label{eq:supp-pooled-mean}\\
 s^2&=\frac{1}{N}\sum_{k=1}^{K}\sum_{i=1}^{n_k}
 (u_{ki}-\mu)\odot(u_{ki}-\mu),\\
 s_j&\leftarrow\max(s_j,10^{-12}).
 \label{eq:supp-pooled-var}
\end{align}
Each client contributes its image count, feature sum, and elementwise
squared-feature sum to compute these moments from aggregated statistics.
The standardized feature is
$v_{ki}=(u_{ki}-\mu)\oslash s$. Validation and test images reuse the
fitting-set $\mu$ and $s$ for feature standardization.

Append a constant coordinate for the intercept and define
\begin{equation}
 a_{ki}=\begin{bmatrix}v_{ki}\\1\end{bmatrix}\in\mathbb R^{d+1},
 \qquad A_k=\begin{bmatrix}a_{k1}^\top\\\vdots\\a_{kn_k}^\top\end{bmatrix},
 \qquad Y_k=\begin{bmatrix}y_{k1}^\top\\\vdots\\y_{kn_k}^\top\end{bmatrix}.
 \label{eq:supp-design}
\end{equation}
For fully observed fitting labels, $Y_k\in\{0,1\}^{n_k\times L}$. Let $R_k\in\{0,1\}^{n_k\times L}$ denote the entrywise observation mask, where $R_{kic}=1$ marks a known binary label and $R_{kic}=0$ marks an unobserved label. The mask assigns zero loss and zero curvature to unobserved labels. Set $B=[W;b^\top]$, with $W\in\mathbb R^{d\times L}$ and $b\in\mathbb R^L$, so that the evidence logits are
\begin{equation}
 Z_k=A_kB,\qquad P_k=\sigma(Z_k),\qquad
 (Z_k)_{ic}=v_{ki}^\top W_{:c}+b_c.
 \label{eq:supp-evidence-logits}
\end{equation}

For a known binary target $y\in\{0,1\}$, the logistic cross-entropy can be written stably as $\ell(q,y)=\log(1+\exp(q))-yq$. Let $R_{kic}=1$ for an observed label and zero for an unknown label. The local regularized objective is
\begin{equation}
 \begin{aligned}
 F_k(B)&=\frac{1}{n_k}\sum_{i=1}^{n_k}\sum_{c=1}^{L}
 R_{kic}\ell((A_kB)_{ic},Y_{kic})
 +\frac{1}{2}\operatorname{tr}(B^\top\Gamma B),\\
 \Gamma&=\begin{bmatrix}(CN)^{-1}I_d&0\\0&0\end{bmatrix}.
 \end{aligned}
 \label{eq:supp-local-objective}
\end{equation}
The intercept is unregularized. The empirical term is normalized by the client image count $n_k$. Unknown labels contribute zero loss and zero curvature under the observation mask. In the label-visibility setting, $R_{kic}$ is the product of the native observation indicator and the client-category visibility indicator. The regularizer uses the total fitting-set size $N$ and selected $C>0$.

Writing $\mathbf 1$ for an all-ones vector with the required dimension, the gradient with an observation mask is
\begin{equation}
 G_k(B):=\nabla F_k(B)
 =\frac{1}{n_k}A_k^\top\bigl(R_k\odot(\sigma(A_kB)-Y_k)\bigr)+\Gamma B.
 \label{eq:supp-evidence-gradient}
\end{equation}
Because the sigmoid cross-entropy is separable over labels, each label has its own $(d+1)\times(d+1)$ Hessian block. Let $p_{k,c}=\sigma(A_kB_{:c})$, and let $D_{k,c}=\operatorname{diag}(R_{k,:,c}\odot p_{k,c}\odot(\mathbf1-p_{k,c}))$. Then
\begin{equation}
 \begin{aligned}
 \nabla^2_{B_{:c}}F_k(B)
 &=\frac{1}{n_k}A_k^\top D_{k,c}A_k+\Gamma,\\
 \nabla^2_{\operatorname{vec}(B)}F_k
 &=\operatorname{blkdiag}_{c=1}^{L}\bigl(\mathcal H_{k,c}(B)\bigr).
 \end{aligned}
 \label{eq:supp-evidence-hessian}
\end{equation}
At inference, for image $x$ and label $c$, the two independently trained predictors are combined in probability space,
\begin{align}
 \pi_c(x)&=(1-\alpha)\sigma(r_\theta(x)_c)
       +\alpha\sigma(a(x)^\top B_{:c}),
 \label{eq:supp-probability-fusion}\\
 q_c(x)&=\logit\!\left(\operatorname{clip}(\pi_c(x),\epsilon,1-\epsilon)\right)+\delta,\\
 \hat y_c(x)&=\mathbf{1}[q_c(x)\geq0].
 \label{eq:supp-offset}
\end{align}
where $a(x)=[v(x)^\top,1]^\top$, $\epsilon=10^{-12}$, and $\alpha,\delta$ are selected using validation data. Prompt training optimizes $\theta$, and the evidence fit optimizes $B$ as separate objectives.

\subsection{Derivation of the Curvature Preconditioner}
\label{sec:curvature-derivation}

\paragraph{1. A uniform upper bound on logistic curvature.}
For one example and label, write $q=a^\top\beta$, $p=\sigma(q)$, and $\ell(q,y)=\log(1+e^q)-yq$. Its first and second derivatives are
\begin{align}
 \frac{\partial\ell}{\partial q}&=p-y,
 &\frac{\partial^2\ell}{\partial q^2}&=p(1-p)\\
 &=\frac{e^q}{(1+e^q)^2}
 =\frac{1}{e^{-q}+2+e^q}
 \leq\frac14,
 \label{eq:supp-sigmoid-curvature}
\end{align}
where the last inequality follows from $e^q+e^{-q}\geq2$. By the chain rule,
\begin{equation}
 \begin{aligned}
 \nabla_\beta\ell(a^\top\beta,y)&=(p-y)a,\\
 \nabla^2_\beta\ell(a^\top\beta,y)&=p(1-p)aa^\top
 \preceq\frac14aa^\top.
 \end{aligned}
 \label{eq:supp-example-hessian-bound}
\end{equation}
Summing examples, dividing by $n_k$, and adding the positive-semidefinite regularizer gives, for every iterate $B$ and every label $c$,
\begin{align}
 \mathcal H_{k,c}(B)
 &=\frac{1}{n_k}A_k^\top D_{k,c}(B)A_k+\Gamma\\
 &\preceq\frac{1}{4n_k}A_k^\top A_k+\Gamma=:M_k.
 \label{eq:supp-local-majorizer}
\end{align}
The matrix $M_k$ is independent of both $B$ and $c$, providing a reusable local upper-curvature model for all $L$ binary classifiers.

\paragraph{2. A shared, positive-definite reference metric.}
The sample-weighted global objective $F_N(B)=\sum_k(n_k/N)F_k(B)$ has Hessian blocks bounded by
\begin{align}
 \sum_{k=1}^{K}\frac{n_k}{N}M_k
 &=\sum_k\frac{n_k}{N}
 \left(\frac{A_k^\top A_k}{4n_k}+\Gamma\right)\\
 &=\frac{1}{4N}\sum_kA_k^\top A_k+\Gamma=:H.
 \label{eq:supp-global-metric}
\end{align}
Partition $A_k=[V_k,\mathbf1]$, where $V_k$ contains the standardized visual features. The feature block receives ridge regularization, and the appended intercept receives positive empirical curvature, making $H$ positive definite:
\begin{equation}
 H=\frac{1}{4N}\sum_k
 \begin{bmatrix}
 V_k^\top V_k&V_k^\top\mathbf1\\
 \mathbf1^\top V_k&n_k
 \end{bmatrix}
 +\begin{bmatrix}(CN)^{-1}I_d&0\\0&0\end{bmatrix}.
 \label{eq:supp-metric-block}
\end{equation}
where $A$ is the vertical concatenation of the $A_k$. For $x=[w^\top,\beta]^\top\neq0$,
\begin{equation}
 x^\top Hx=\frac{1}{4N}\sum_k\|V_kw+\beta\mathbf1\|_2^2
 +\frac{1}{CN}\|w\|_2^2>0.
 \label{eq:supp-metric-positive}
\end{equation}
If $w\neq0$, the ridge term is strictly positive. If $w=0$, then $\beta\neq0$ and the intercept contribution is strictly positive. Therefore $H\succ0$, and it admits a Cholesky factorization
\begin{equation}
 H=SS^\top,
 \qquad S\text{ nonsingular and lower triangular}.
 \label{eq:supp-cholesky}
\end{equation}
This lower-factor convention fixes the coordinate transforms and triangular solves used below. Since all clients share frozen fitting features, they aggregate Gram sufficient statistics $A_k^\top A_k$. The resulting $(d+1)\times(d+1)$ matrix and its factorization are reused for every label and communication round.

\paragraph{3. Whitening and the client-specific relative smoothness.}
For client $k$, the local upper bound is $M_k$. Introduce whitened parameters $U=S^\top B$, so that $B=S^{-\top}U$. For a perturbation $\Delta_B=S^{-\top}\Delta_U$, the squared $H$-metric becomes Euclidean:
\begin{equation}
 \|\Delta_B\|_H^2
 :=\operatorname{tr}(\Delta_B^\top H\Delta_B)
 =\operatorname{tr}(\Delta_U^\top\Delta_U)
 =\|\Delta_U\|_F^2.
 \label{eq:supp-whitening}
\end{equation}
The local Hessian in the whitened coordinates is related by congruence:
\begin{equation}
 \nabla_U^2F_{k,c}(S^{-\top}U)
 =S^{-1}\nabla_B^2F_{k,c}(B)S^{-\top}
 \preceq S^{-1}M_kS^{-\top}.
 \label{eq:supp-whitened-hessian}
\end{equation}
The tightest scalar smoothness constant implied by this matrix bound is
\begin{align}
 L_k&:=\lambda_{\max}(S^{-1}M_kS^{-\top})\\
 &=\max_{x\neq0}\frac{x^\top M_kx}{x^\top Hx}
 =\min\{L\geq0:M_k\preceq LH\}.
 \label{eq:supp-generalized-eigenvalue}
\end{align}
The Rayleigh quotient follows by setting $z=S^\top x$ in the eigenvalue quotient of $S^{-1}M_kS^{-\top}$; the last equality is the Loewner-order characterization of the largest generalized eigenvalue of $(M_k,H)$. Thus, for every label and every $U$,
\begin{equation}
 0\preceq\nabla_U^2F_{k,c}(S^{-\top}U)\preceq L_k I_{d+1}.
 \label{eq:supp-relative-smoothness}
\end{equation}
This client-specific bound accounts for how the local design Gram matrix sits relative to the common, sample-weighted metric. Clients compute it from shared feature geometry and Gram statistics.

\paragraph{4. The preconditioned step as a metric proximal minimizer.}
For a matrix perturbation $\Delta$, Taylor's theorem with an integral Hessian remainder and \cref{eq:supp-relative-smoothness} yields
\begin{align}
 F_k(B+\Delta)
 &=F_k(B)+\langle G_k(B),\Delta\rangle+R_k(B,\Delta),\\
 R_k(B,\Delta)
 &=\int_0^1(1-t)\,\operatorname{vec}(\Delta)^\top\\
 &\quad\nabla^2_{\operatorname{vec}(B)}F_k(B+t\Delta)\\
 &\quad\cdot\operatorname{vec}(\Delta)\,dt,\\
 F_k(B+\Delta)&\leq F_k(B)+\langle G_k(B),\Delta\rangle\\
 &\quad+\frac{L_k}{2}\|\Delta\|_H^2,\\
 &\langle X,Y\rangle:=\operatorname{tr}(X^\top Y).
 \label{eq:supp-second-order-majorizer}
\end{align}
The coefficient $1/2$ follows from $\int_0^1(1-t)dt=1/2$. Consider the quadratic model with a conservative curvature parameter $\eta_k^{-1}$:
\begin{equation}
 \begin{aligned}
 \mathcal Q_k(\Delta;B)&=\langle G_k(B),\Delta\rangle\\
 &\quad+\frac{1}{2\eta_k}\operatorname{tr}(\Delta^\top H\Delta),\\
 \eta_k&=\frac{0.8}{L_k}.
 \end{aligned}
 \label{eq:supp-proximal-model}
\end{equation}
Because $\eta_k^{-1}=1.25L_k\geq L_k$, this model upper-bounds the quadratic remainder in \cref{eq:supp-second-order-majorizer}. Its first-order condition is
\begin{equation}
 \nabla_\Delta\mathcal Q_k
 =G_k(B)+\eta_k^{-1}H\Delta=0,
 \qquad
 \Delta_k^*=-\eta_kH^{-1}G_k(B).
 \label{eq:supp-proximal-solution}
\end{equation}
The resulting local update is preconditioned gradient descent in the shared metric. Numerically, triangular solves with the Cholesky factor compute the required $H^{-1}G_k(B)$ product:
\begin{equation}
 \begin{aligned}
 SX_k&=G_k(B),\qquad S^\top D_k=X_k,\\
 D_k&=H^{-1}G_k(B),\qquad B^+=B-\eta_kD_k.
 \end{aligned}
 \label{eq:supp-triangular-solve}
\end{equation}
For all $L$ labels, the triangular solves use the same factor $S$ and right-hand side matrix $G_k(B)$, retaining the shared cross-feature geometry while keeping label outputs separable.

\paragraph{5. One-step descent and federated composition.}
Substituting $\Delta_k^*=-\eta_kH^{-1}G_k$ into the second-order upper bound gives
\begin{align}
 F_k(B^+)
 &\leq F_k(B)-\eta_k\|H^{-1/2}G_k\|_F^2
 +\frac{L_k\eta_k^2}{2}\|H^{-1/2}G_k\|_F^2\\
 &=F_k(B)-\eta_k\left(1-\frac{L_k\eta_k}{2}\right)
   \|H^{-1/2}G_k\|_F^2\\
 &=F_k(B)-0.6\eta_k\|H^{-1/2}G_k\|_F^2,
 \label{eq:supp-local-descent}
\end{align}
since $L_k\eta_k=0.8$. Each local update therefore decreases $F_k$ whenever $G_k\neq0$. Across multiple local steps, each client uses its current iterate with the same fixed $H$ and $\eta_k$, then returns $B_k^{u,J}$ after $J$ updates. The server averages the returned heads:
\begin{equation}
 B^{u+1}=\frac{1}{K}\sum_{k=1}^{K}B_k^{u,J},
 \qquad B_k^{u,0}=B^u.
 \label{eq:supp-federated-aggregation}
\end{equation}
The descent inequality characterizes each local update. In the implementation, clients take $J=5$ local preconditioned steps per round for 100 full-participation rounds, and the server averages their returned heads. Feature Gram aggregation and Cholesky factorization are performed once, amortizing the factorization over labels and rounds. Each client uses one shared factor for all $L$ columns of its gradient matrix, so the preconditioner captures cross-feature geometry while binary logistic losses remain separable across labels. Figure~\ref{fig:s3-round-trajectories} reports the resulting global optimization trajectories.

%% file: sec/B_experimental_protocol.tex
\section{Experimental Protocol and Reproducibility}
\label{sec:experimental-protocol}

This section introduces the six image datasets used in our general-object, large-scale multi-label, pedestrian-attribute, and facial-attribute experiments, then consolidates their splits, client partitions, training configuration, and analytic compute and communication costs. The main benchmark ran on one NVIDIA RTX PRO 6000 Blackwell GPU. Communication costs are calculated from model dimensions as uncompressed state-equivalent payloads.

\subsection{Optimization geometry and training trajectories}
\label{sec:optimization-diagnostics}

The following figures examine the curvature preconditioner (CP) at three complementary levels: conditioning of the initial quadratic model, optimization trajectories, and sensitivity of fused predictions to inference parameters. Together, they connect the geometry of the update rule with its training behavior and the metric response over the fusion grid.

\paragraph{Figure~\ref{fig:s2-cp-identity-spectrum}: initial curvature.}
The three panels compare the eigenvalues of the equal-client initial Hessian in the original coordinates, using the identity metric, and in the shared CP-transformed coordinates. The horizontal axis orders the 513 eigenvalues by rank, while the vertical axis reports their magnitudes on a logarithmic scale. Under the identity metric, the eigenvalues span a broad range and rise sharply at the largest ranks, indicating directions with substantially different curvature. The transformed spectra are much flatter over most of the rank range. The condition numbers printed in the panels quantify this change: they decrease from 313.0 to 1.35 on VOC2007 ($K=2$), from 828.0 to 3.12 on COCO2014 ($K=8$), and from 831.3 to 2.06 on NUS-WIDE ($K=8$). Across these three initial Hessians, the shared transformation reduces the ratio between the largest and smallest eigenvalues by roughly two orders of magnitude. This comparison characterizes the initial curvature used to motivate the preconditioner.

\paragraph{Figure~\ref{fig:s3-round-trajectories}: optimization over rounds.}
The three panels track matched CP and identity-metric experiments on VOC2007 for 100 communication rounds. The equal-client regularized objective and global gradient Frobenius norm appear on logarithmic axes. Both decrease under the two metrics, with the CP curves falling more rapidly in the early rounds and reaching lower endpoint values. At round 100, the objective is 0.896 with CP and 1.263 with the identity metric; the corresponding gradient norms are 0.035 and 0.120. The right panel reports test mAP after each round at the fixed fusion setting $(\alpha,\delta)=(0.5,0.5)$. CP starts near 92.3\%, remains comparatively stable, and ends at 92.26\%; the identity-metric trajectory starts near 90.0\%, improves over the rounds, and ends at 92.41\%. These curves show faster objective and gradient reduction with CP alongside similar final test mAP in this matched run. Model and hyperparameter selection follow the validation protocol described in Section~\ref{sec:feature-evidence}.

\paragraph{Figure~\ref{fig:s4-alpha-delta-surface}: fusion sensitivity.}
The three surfaces show VOC2007 test mAP, class F1, and overall F1 over the fusion coefficient $\alpha$ and global logit offset $\delta$. In the probability fusion, $\alpha$ controls the relative contribution of the evidence predictor, with the prompt predictor weighted by $1-\alpha$; $\delta$ is then added to the fused logit. The star at $(0.6,0.5)$ marks a reference point. Changing $\delta$ shifts every logit by the same constant and leaves each label's ranking unchanged at a fixed $\alpha$, so mAP is flat along the offset direction. CF1 and OF1 depend on the zero-logit decision threshold and vary with both the fusion weight and offset. The surfaces visualize test-metric sensitivity across this grid; model selection uses validation data, as described in Section~\ref{sec:feature-evidence}.

\subsection{Introduction of datasets}
\label{sec:dataset-overview}

\noindent\textbf{VOC2007.} VOC2007 is a multi-label object-recognition benchmark with 20 object categories. We use the standard 5,011-image trainval partition and 4,952-image test partition. The trainval partition is split into 2,501 training and 2,510 validation images for model selection. Difficult object annotations count as negative labels during evaluation.

\noindent\textbf{COCO2014.} COCO2014 contains everyday scenes annotated for 80 object categories, with multiple objects and labels commonly present in each image. Our filtered subset contains 13,548 fitting and 6,366 test images, as detailed in Table~5.

\noindent\textbf{NUS-WIDE.} NUS-WIDE contains web images annotated with 81 semantic concepts. Our filtered subset contains 14,212 fitting and 9,606 test images, as detailed in Table~5.

\noindent\textbf{Open Images V6.} Open Images V6 is a large-scale image-recognition and localization dataset with image-level labels and spatial annotations. Our benchmark uses a fixed 40-class subset with 10,000 training, 2,500 validation, and 4,000 test images. Native unknown labels are masked during loss and metric computation.

\noindent\textbf{CelebA.} CelebA is a facial-attribute recognition dataset with 40 binary attributes. Our subset experiments use the client-count and heterogeneous-label protocols summarized in Tables~\ref{tab:celeba-table2} and~\ref{tab:celeba-table3}.

\noindent\textbf{PA-100K.} PA-100K contains pedestrian images annotated with 26 person attributes. Our subset experiments use the client-count and heterogeneous-label protocols summarized in Tables~\ref{tab:pa100k-table2} and~\ref{tab:pa100k-table3}.

For Table~3, $H_{\rm label}$ is the mean pairwise Jaccard distance between client-visible category sets. Labels outside a client's visible set are masked in its supervised loss. COCO2014 and NUS-WIDE use images with at least five positive labels in the label-heterogeneity experiment. Their Table~2 client-count sweeps span $K=8$ to $80$ for COCO2014 and $K=8$ to $81$ for NUS-WIDE.

Figure~\ref{fig:partition-protocols} summarizes the client-count partition controlled by $t$ and the client-label visibility partition measured by $H_{\rm label}$.

We report mAP, class F1 (CF1), and overall F1 (OF1) as percentages. Average precision uses the non-interpolated precision-recall staircase; VOC difficult labels receive negative targets during evaluation, and NUS-WIDE averages all 81 categories, assigning zero AP to categories with no positive examples. CF1 and OF1 use the zero-logit decision threshold after applying the selected offset.

\paragraph{Open Images V6 qualitative localization.}
Figure~\ref{fig:openimages-v6-cam} shows class activation maps for representative Open Images V6 predictions from FedMPT and FedCAE. The heatmaps provide a qualitative view of the image regions associated with each method's predictions.

The round-based payload for a model with $P$ parameters and $m_r$ active clients is $2m_rP$ scalars per round, counting one download and one upload per active client. The Table~3 schedule samples two clients per round; full-participation protocols use $m_r=K$. The benchmark ran on one NVIDIA RTX PRO 6000 Blackwell GPU, with secure aggregation disabled. Table~\ref{tab:s3-compute-communication} reports analytic operation counts and uncompressed state-equivalent payloads; runtime and network traffic measurements fall outside the reported quantities.

\paragraph{Open Images V6 extension.}
Table~\ref{tab:openimages-table2} uses normalized frozen CLS features for K-means client assignment, with $K=4,8,16,24,32,40$ across the six $t$ settings. It uses 100 pilot rounds, then a fresh 100-round refit on train plus validation images. The label-visibility experiment fixes a ten-client Dirichlet-$0.5$ image assignment and varies nested client-label masks. The realized pairwise-Jaccard heterogeneity is reported for each setting. It uses 100 rounds, samples two clients per round, and performs 20 local steps per active client with batch size 32. The reported client-count sweep uses test metrics after validation-based model and threshold selection.

\paragraph{CelebA and PA-100K subset experiments.}
Tables~\ref{tab:celeba-table2}--\ref{tab:pa100k-table3} report the 20-round subset scans. The client-count sweeps sample 5,000 training images per round during pilot and refit. The heterogeneous-label experiments use ten clients, two active clients per round, and nested client-visible attribute sets. For each setting, FedCAE is compared with the strongest of the other 11 methods; averages are computed over the displayed settings.

\setcounter{figure}{5}
\begin{figure}[t]
\centering
\includegraphics[width=\columnwidth]{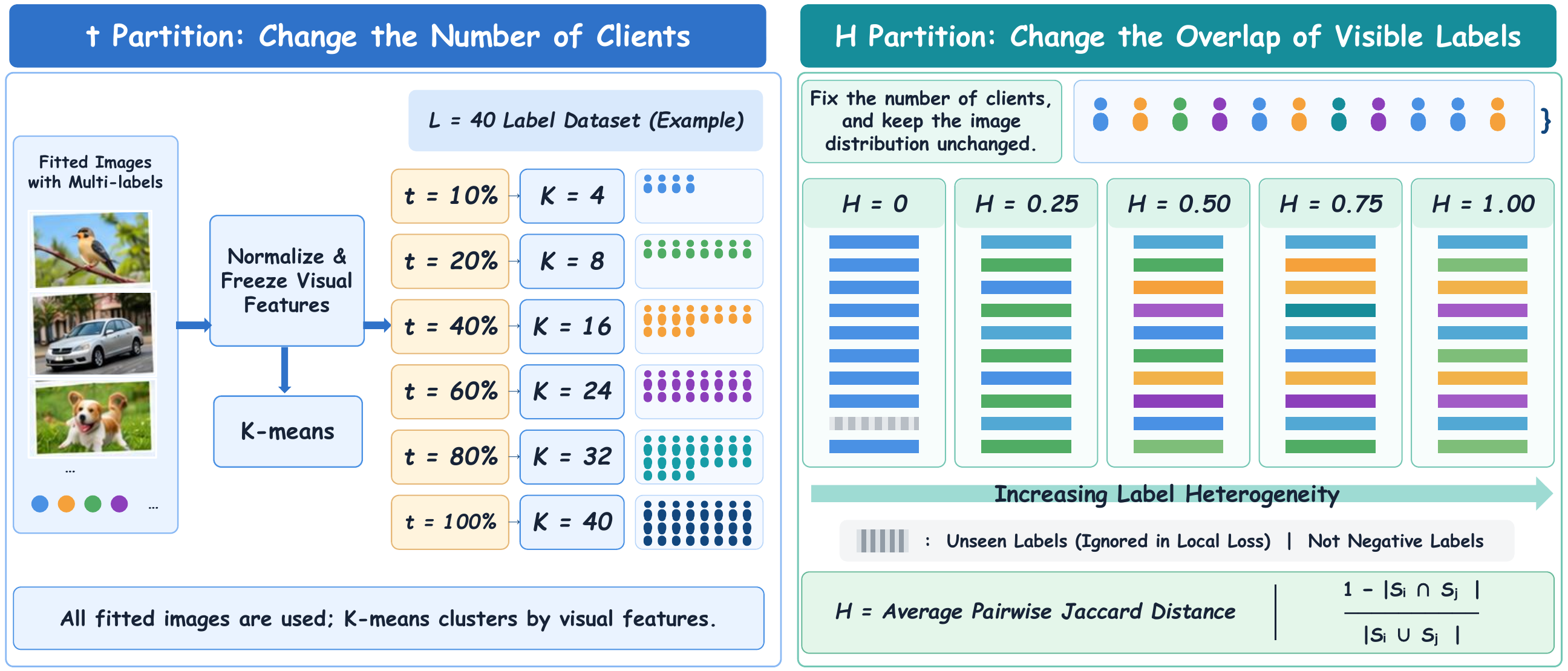}
\caption{\textbf{Client and label partition protocols.} The $t$ setting controls the number of clients assigned by K-means on normalized visual features. The $H_{\rm label}$ setting controls the overlap of client-visible label sets while holding image assignments fixed.}
\label{fig:partition-protocols}
\end{figure}
\setcounter{figure}{6}
\begin{figure}[!htbp]
\centering
\includegraphics[width=\columnwidth]{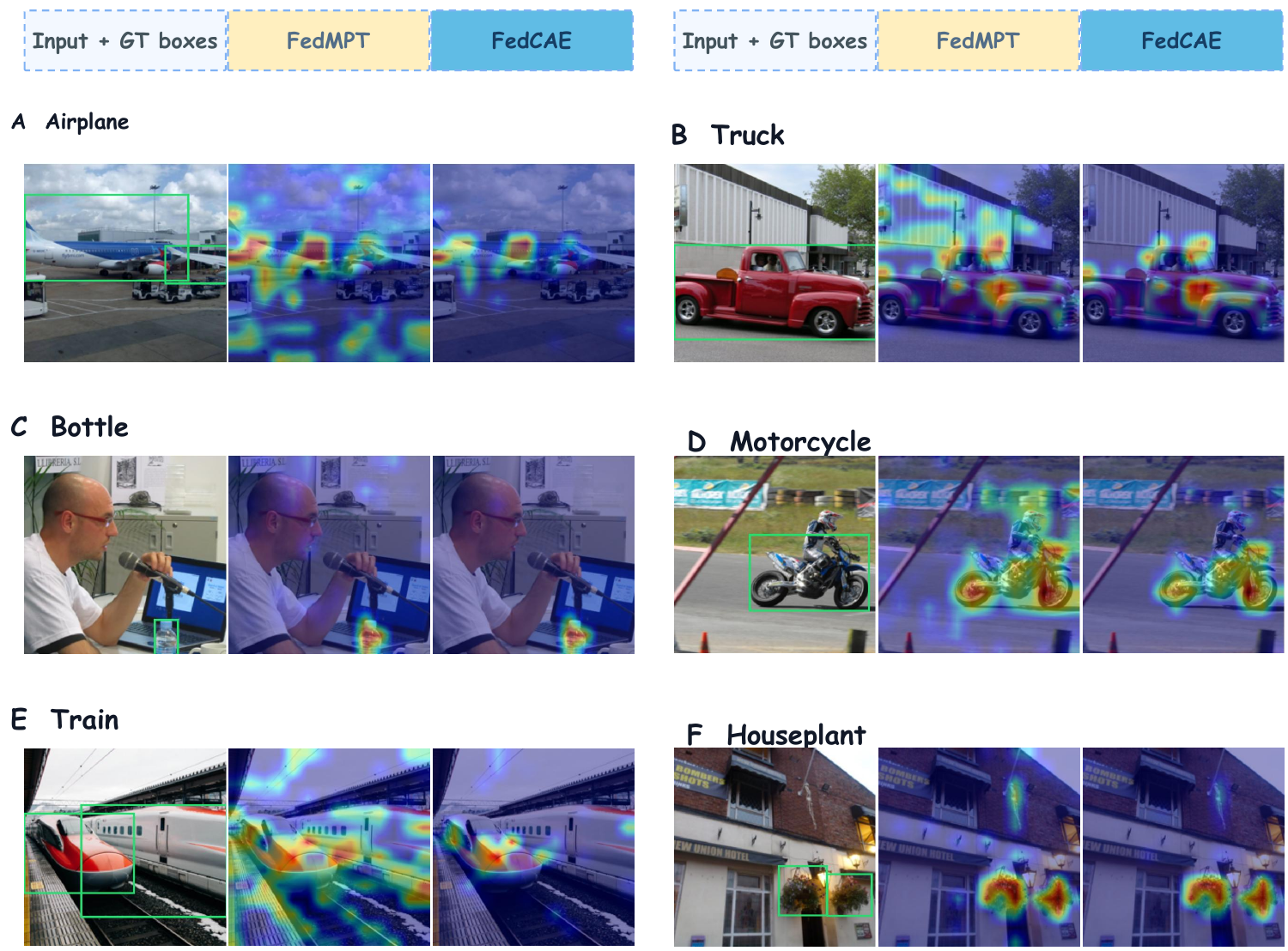}
\caption{\textbf{Open Images V6 class activation maps.} In these examples, FedCAE shows less diffuse activation over background regions and more concentrated responses in regions relevant to the category descriptions than FedMPT.}
\label{fig:openimages-v6-cam}
\end{figure}

\begin{figure}[!htbp]
\centering
\includegraphics[width=\columnwidth]{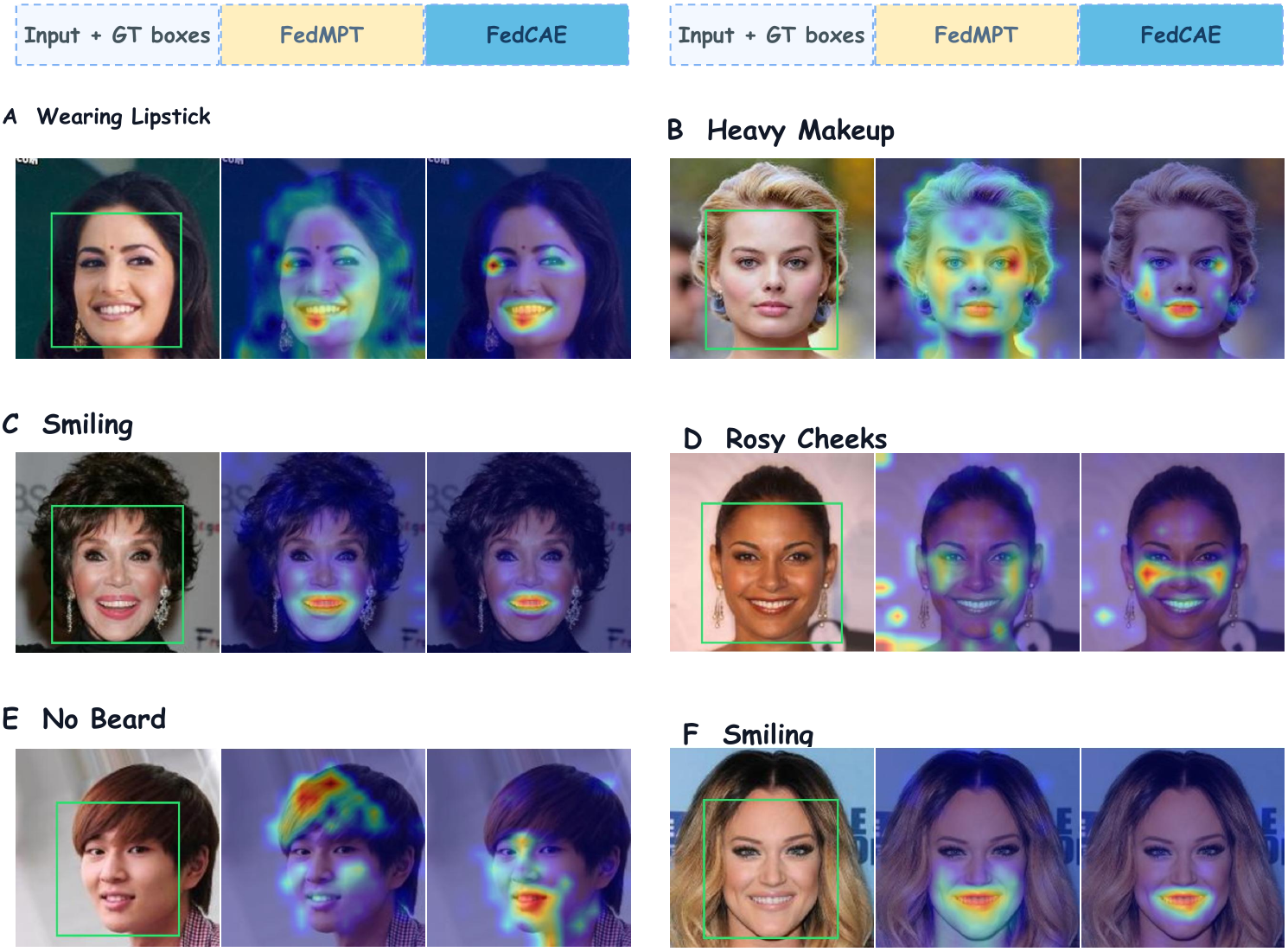}
\caption{\textbf{CelebA CAM examples.} Each group shows the same face as the original image, FedMPT CAM, and FedCAE CAM. In these examples, FedCAE shows less diffuse background activation and more concentrated responses in facial regions relevant to the specified attributes. A, Wearing Lipstick. B, Heavy Makeup. C, Smiling. D, Rosy Cheeks. E, No Beard. F, Smiling.}
\label{fig:celeba-cam-examples}
\end{figure}
\onecolumn
\input{sec/figures_s2_s4}

\twocolumn

\begin{table*}[t]
\centering
\caption{\textbf{Datasets and client-partition protocols.} Table~2 varies the number of clients using normalized visual features and K-means. Table~3 fixes image assignments and varies client-visible label sets. COCO2014 and NUS-WIDE use the filtered subsets described in the main text.}
\label{tab:s1-datasets-partitions}
\small
\setlength{\tabcolsep}{3pt}
\renewcommand{\arraystretch}{1.15}
\begin{tabular}{@{}p{1.5cm}p{1.0cm}p{3.8cm}p{5.0cm}p{4.5cm}@{}}
\toprule
Dataset & \shortstack[l]{Label\\count} & Fit / val / test images & Table~2 client sweep & Table~3 label visibility \\
\midrule
VOC2007 & 20 & Train 2,501 / validation 2,510; trainval refit 5,011 / test 4,952 & K-means on normalized visual features; $t=10,20,40,60,80,100\%$ gives $K=2,4,8,12,16,20$. & Ten clients; image assignments and fitting/test splits fixed across $H_{\rm label}=0,0.25,0.5,0.75,1$. \\
COCO2014 & 80 & Fitting 13,548; test 6,366 & K-means on normalized visual features; 8 clients at $t=10\%$ and 80 at $t=100\%$; all fitting images retained. & Ten clients; fixed image assignment and splits; nested visible-label masks span shared to disjoint label sets. \\
NUS-WIDE & 81 & Fitting 14,212; test 9,606 & K-means on normalized visual features; 8 clients at $t=10\%$ and 81 at $t=100\%$; all fitting images retained. & Ten clients; fixed image assignment and splits; nested visible-label masks span shared to disjoint label sets. \\
\bottomrule
\end{tabular}
\end{table*}

\begin{table*}[t]
\centering
\caption{\textbf{Reported hyperparameters and validation settings.} The table summarizes dataset-specific training configurations and selection procedures recorded for the experiments.}
\label{tab:s2-hyperparameters}
\small
\setlength{\tabcolsep}{4pt}
\renewcommand{\arraystretch}{1.15}
\begin{tabular}{@{}p{2.0cm}p{3.1cm}p{5.4cm}p{5.7cm}@{}}
\toprule
Component & Parameter & Setting & Validation or scope \\
\midrule
Backbone & Visual encoder & Frozen CLIP ViT-B/16; CLS feature dimension $d=512$. & Shared frozen representation across the prompt and evidence branches. \\
Prompt branch & Optimizer & SGD; initial learning rate $10^{-3}$; cosine decay; momentum $0.9$; weight decay $10^{-5}$. & VOC prompt-training configuration reported in the main text. \\
Prompt branch & Loss and batch & Asymmetric loss (ASL); score multiplier 400; batch size 32. & One local epoch per client per round; retain client momentum and input order. \\
Prompt branch & Budget & 100 pilot rounds followed by 100 full-data refit rounds. & Pilot validation selects the configuration used for the full-data refit. \\
Evidence branch & Objective and regularization & Multi-label logistic loss; $\Gamma=\operatorname{diag}((CN)^{-1}I_d,0)$; unregularized bias. & Feature moments use fitting images only; prompt/normalization arithmetic is float32 and evidence fitting/statistics use float64. \\
Evidence branch & Optimizer and budget & VOC uses the archived sample-weighted global L-BFGS evidence fit. COCO/NUS-WIDE use 100 rounds of equal-client parameter FedAvg with five full-batch CP steps per client per round. & This records the dataset-specific implementations used in the archived benchmark experiments. \\
Evidence branch & Regularization $C$ & Documented VOC validation grid: $\{0.001,0.01,0.1,1,10\}$. & Select on validation before fusion selection. Other archived settings retain their dataset-specific validation-selected values. \\
Fusion & Mixing weight $\alpha$ & Main-text sensitivity sweep reports a 0.1 grid over $[0,1]$, with a focused view over $[0.35,1]$; the reported operating point is $\alpha=0.6$. & Table~3 fixes $\alpha=0.6$ across label-visibility levels. \\
Fusion & Global offset $\delta$ & One global logit offset selected on validation. & Selection is performed for each dataset and client setting. \\
Label heterogeneity & Participation and local work & Ten clients; 100 rounds; two clients sampled per round; 20 local steps per active client; batch size 32. & The same image assignments and fitting/test splits are used across the five nested label-visibility levels. \\
\bottomrule
\end{tabular}
\end{table*}

\begin{table*}[t]
\centering
\caption{\textbf{Analytic compute and communication costs.} Let $d=512$, $P_{\rm e}=(d+1)L$, and $m_r$ be the number of active clients in round $r$. Payload counts assume uncompressed parameter states and exclude transport headers.}
\label{tab:s3-compute-communication}
\small
\setlength{\tabcolsep}{4pt}
\renewcommand{\arraystretch}{1.15}
\begin{tabular}{@{}p{2.3cm}p{4.7cm}p{5.0cm}p{4.1cm}@{}}
\toprule
Operation & Compute & Per-client communication-equivalent & Frequency and accounting \\
\midrule
Frozen feature extraction & One frozen ViT-B/16 forward pass per image; cached feature width 512. & The encoder remains frozen; trainable updates concern prompt and evidence parameters. A cached FP16 feature occupies 1,024 bytes. & One pass per image split; encoder weights remain frozen. \\
CP setup & Gram accumulation $O(Nd^2)$; Cholesky factorization $O(d^3)$; client spectral bounds from $(d+1)\times(d+1)$ matrices. & One symmetric $513\times513$ Gram statistic per client; shared factor has 513 rows. & One-time setup per fitting configuration, reused across labels and rounds. \\
Prompt update & Method-specific local prompt training; cost depends on the method's trainable prompt count $P_{\rm p}$. & Broadcast and upload $P_{\rm p}$ FP32 scalars each, or $8P_{\rm p}$ bytes per active client per round. & The trainable prompt count $P_{\rm p}$ varies by baseline. \\
Evidence update & Per full-batch gradient $O(n_k dL)$; triangular solves $O(d^2L)$ per local step. & $P_{\rm e}=513L$ FP64 parameters downloaded and uploaded, or $16P_{\rm e}$ bytes per active client per round. & COCO: $L=80$, $P_{\rm e}=41{,}040$, 656{,}640 bytes. NUS-WIDE: $L=81$, $P_{\rm e}=41{,}553$, 664{,}848 bytes. \\
VOC evidence head & $P_{\rm e}=513\times20=10{,}260$ parameters. & Its parameter-state equivalent is 164,160 bytes per active client per round if communicated in FP64. & The archived VOC evidence fit uses sample-weighted global L-BFGS; this entry reports the head-size equivalent. \\
\bottomrule
\end{tabular}
\end{table*}

\input{sec/table_s4_openimages_table2}
\input{sec/table_9_celeba_table2}
\input{sec/table_10_celeba_table3}
\clearpage
\input{sec/table_11_pa100k_table2}
\input{sec/table_12_pa100k_table3}

%% file: sec/figures_s2_s4.tex
\clearpage
\setcounter{figure}{6}
\begin{figure}[!htbp]
\centering
\includegraphics[width=0.82\textwidth]{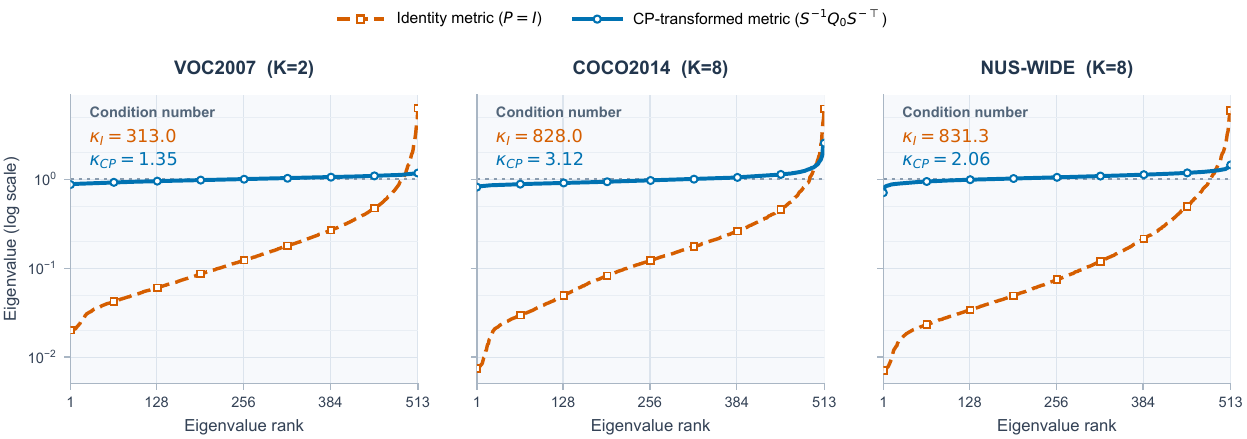}
\caption{\textbf{Initial Hessian eigenvalue spectra under identity and CP metrics.} Spectra of the equal-client initial Hessian across VOC2007 ($K=2$), COCO2014 ($K=8$), and NUS-WIDE ($K=8$). The CP transformation reduces the condition number in all three settings.}
\label{fig:s2-cp-identity-spectrum}
\end{figure}

\begin{figure}[!htbp]
\centering
\includegraphics[width=0.82\textwidth]{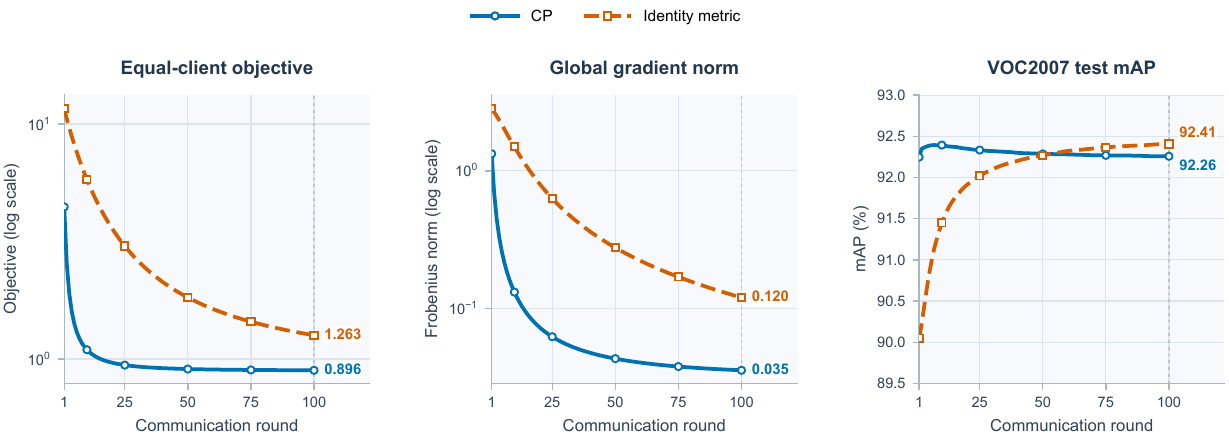}
\caption{\textbf{Optimization trajectories over 100 communication rounds.} Equal-client regularized objective, global gradient Frobenius norm, and VOC2007 test mAP for matched CP and identity-metric experiments. Test mAP is evaluated after each round at the fixed fusion setting $(\alpha,\delta)=(0.5,0.5)$; model and hyperparameter selection follow the validation protocol.}
\label{fig:s3-round-trajectories}
\end{figure}

\begin{figure}[!htbp]
\centering
\includegraphics[width=0.82\textwidth]{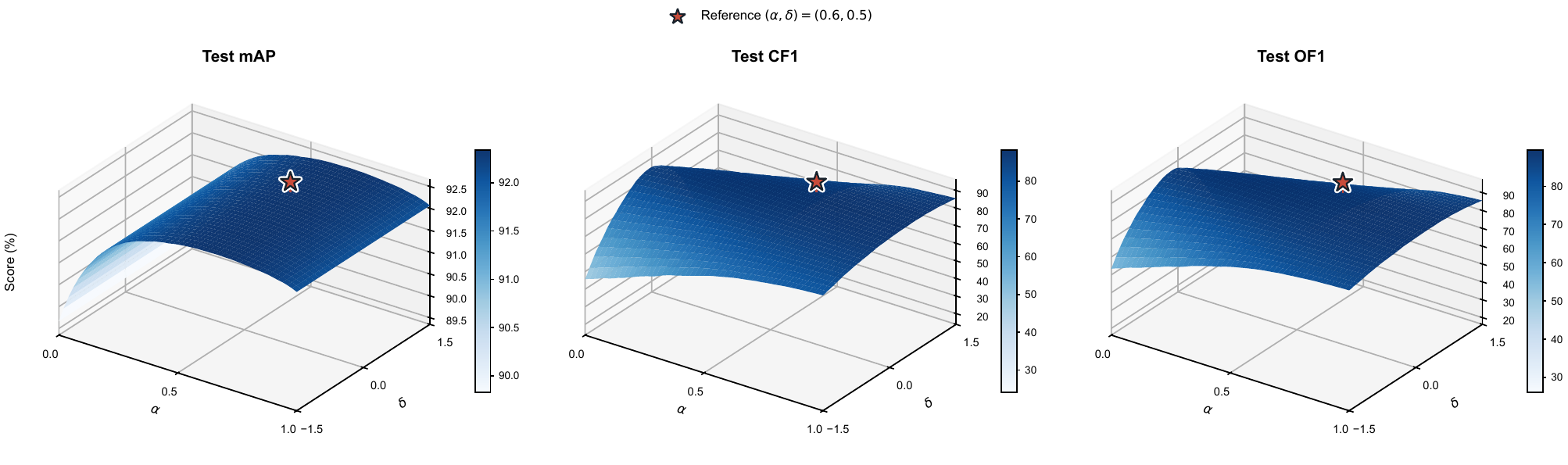}
\caption{\textbf{VOC2007 test metrics across fusion weights and logit offsets.} Three-dimensional surfaces show test mAP, class F1, and overall F1 over the $(\alpha,\delta)$ grid. The star marks $(0.6,0.5)$ as a reference point. Because $\delta$ adds a constant to every logit, mAP is invariant along each fixed-$\alpha$ slice. Operating parameters are selected using validation data.}
\label{fig:s4-alpha-delta-surface}
\end{figure}

%% file: sec/table_s4_openimages_table2.tex
\begin{table*}[t]
\centering
\caption{\textbf{Open Images V6 client-count sweep across six settings.} Results use the 40-class Open Images V6 subset and $K=4,8,16,24,32,40$ clients for $t=10,20,40,60,80,100\%$, respectively. Entries are test-set percentages. We underline the strongest of the other 11 methods in each column, bold FedCAE, and report its gain over that baseline in percentage points. Avg is the arithmetic mean over the displayed settings.}
\label{tab:openimages-table2}
\fontsize{7.3}{8.8}\selectfont
\setlength{\tabcolsep}{0.5pt}
\renewcommand{\arraystretch}{1.45}
\resizebox{\textwidth}{!}{%
\begin{tabular}{@{}l|rrr|rrr|rrr|rrr|rrr|rrr|rrr@{}}
\toprule
Methods & \multicolumn{3}{c|}{$t=10\%$} & \multicolumn{3}{c|}{$t=20\%$} & \multicolumn{3}{c|}{$t=40\%$} & \multicolumn{3}{c|}{$t=60\%$} & \multicolumn{3}{c|}{$t=80\%$} & \multicolumn{3}{c|}{$t=100\%$} & \multicolumn{3}{c}{Avg}\\
\cmidrule(lr){2-4} \cmidrule(lr){5-7} \cmidrule(lr){8-10} \cmidrule(lr){11-13} \cmidrule(lr){14-16} \cmidrule(lr){17-19} \cmidrule(lr){20-22}
 & mAP & CF1 & OF1 & mAP & CF1 & OF1 & mAP & CF1 & OF1 & mAP & CF1 & OF1 & mAP & CF1 & OF1 & mAP & CF1 & OF1 & mAP & CF1 & OF1\\
\midrule
Fed-DualCoOp & 88.23 & 83.46 & 90.55 & 88.54 & \underline{83.14} & 90.49 & 87.57 & 82.93 & 90.20 & 87.29 & 82.13 & 90.10 & 86.82 & 81.91 & 90.03 & 86.09 & 81.45 & \underline{89.80} & 87.42 & 82.50 & 90.19\\
Fed-SCPNet & 86.00 & 81.03 & 88.77 & 85.21 & 80.46 & 88.20 & 83.32 & 80.06 & 88.12 & 82.34 & 79.99 & 88.14 & 80.01 & 79.11 & 87.69 & 79.89 & 79.16 & 87.68 & 82.80 & 79.97 & 88.10\\
Fed-MaPLe & \underline{90.09} & 83.44 & \underline{90.65} & \underline{89.19} & 83.07 & \underline{90.52} & \underline{88.64} & \underline{83.37} & \underline{90.58} & \underline{88.13} & \underline{83.04} & \underline{90.45} & 87.30 & \underline{82.62} & \underline{90.15} & 86.57 & \underline{81.86} & 89.73 & \underline{88.32} & \underline{82.90} & \underline{90.35}\\
FedPGP & 86.34 & 82.14 & 89.67 & 85.39 & 81.81 & 89.61 & 84.70 & 80.52 & 88.91 & 83.85 & 80.82 & 89.01 & 83.35 & 80.32 & 88.75 & 83.39 & 80.11 & 88.59 & 84.50 & 80.95 & 89.09\\
Fed-TCP & 84.13 & 81.85 & 89.44 & 83.40 & 81.33 & 89.29 & 82.65 & 81.26 & 89.18 & 81.64 & 80.79 & 89.09 & 81.67 & 80.41 & 88.79 & 81.48 & 80.60 & 88.92 & 82.50 & 81.04 & 89.12\\
FedTPG & 83.05 & 80.69 & 89.09 & 82.39 & 80.54 & 88.95 & 81.66 & 80.72 & 88.96 & 81.22 & 80.59 & 88.87 & 81.18 & 80.97 & 89.05 & 80.75 & 80.43 & 88.88 & 81.71 & 80.66 & 88.97\\
Fed-PosCoOp & 76.08 & 77.05 & 87.07 & 74.91 & 77.39 & 87.25 & 74.71 & 79.16 & 87.94 & 74.52 & 79.16 & 87.94 & 74.33 & 79.16 & 87.94 & 74.83 & 79.72 & 88.14 & 74.90 & 78.61 & 87.71\\
FedAWA & 86.02 & 81.51 & 89.76 & 85.53 & 82.06 & 89.77 & 84.72 & 81.13 & 89.56 & 84.53 & 81.85 & 89.70 & 84.25 & 80.81 & 89.37 & 84.10 & 80.97 & 89.41 & 84.86 & 81.39 & 89.59\\
Fed-RAM & 88.81 & \underline{83.85} & 90.05 & 88.14 & 82.89 & 89.84 & 87.80 & 82.38 & 89.50 & 87.50 & 81.96 & 89.44 & \underline{87.42} & 81.76 & 89.36 & \underline{87.09} & 81.28 & 89.14 & 87.79 & 82.35 & 89.55\\
FedMVP & 78.47 & 79.20 & 88.01 & 78.47 & 78.66 & 87.26 & 78.62 & 79.08 & 87.80 & 78.59 & 79.21 & 88.03 & 78.60 & 79.41 & 88.07 & 78.41 & 79.20 & 87.99 & 78.53 & 79.13 & 87.86\\
FedMPT & 87.02 & 81.07 & 89.71 & 86.69 & 81.30 & 89.63 & 85.65 & 80.99 & 89.40 & 85.29 & 81.53 & 89.38 & 84.93 & 80.96 & 89.46 & 84.29 & 80.35 & 88.99 & 85.65 & 81.03 & 89.43\\
\rowcolor{black!5}
\textbf{FedCAE} & \textbf{91.14} & \textbf{84.08} & \textbf{90.85} & \textbf{91.03} & \textbf{84.20} & \textbf{90.96} & \textbf{90.89} & \textbf{83.48} & \textbf{90.79} & \textbf{90.93} & \textbf{83.89} & \textbf{90.91} & \textbf{90.96} & \textbf{83.24} & \textbf{90.69} & \textbf{90.76} & \textbf{84.00} & \textbf{90.92} & \textbf{90.95} & \textbf{83.81} & \textbf{90.85}\\
\rowcolor{black!5}
\textcolor{red}{$\Delta$ vs. best baseline} & \textcolor{red}{\textbf{+1.05}} & \textcolor{red}{\textbf{+0.23}} & \textcolor{red}{\textbf{+0.20}} & \textcolor{red}{\textbf{+1.84}} & \textcolor{red}{\textbf{+1.06}} & \textcolor{red}{\textbf{+0.44}} & \textcolor{red}{\textbf{+2.25}} & \textcolor{red}{\textbf{+0.11}} & \textcolor{red}{\textbf{+0.21}} & \textcolor{red}{\textbf{+2.80}} & \textcolor{red}{\textbf{+0.85}} & \textcolor{red}{\textbf{+0.46}} & \textcolor{red}{\textbf{+3.54}} & \textcolor{red}{\textbf{+0.61}} & \textcolor{red}{\textbf{+0.54}} & \textcolor{red}{\textbf{+3.67}} & \textcolor{red}{\textbf{+2.14}} & \textcolor{red}{\textbf{+1.12}} & \textcolor{red}{\textbf{+2.63}} & \textcolor{red}{\textbf{+0.92}} & \textcolor{red}{\textbf{+0.51}}\\
\bottomrule
\end{tabular}%
}
\end{table*}

%% file: sec/table_9_celeba_table2.tex
\begin{table*}[t]
\centering
\caption{\textbf{CelebA client-count sweep across six settings.} Results use 5,000 training images sampled per round for 20 pilot and 20 refit rounds. The six settings use $K=4,8,16,24,32,40$ clients, respectively. Entries are test-set percentages. We underline the strongest of the other 11 methods in each column, bold FedCAE, and report its gain over that baseline in percentage points. Avg is the arithmetic mean over the displayed settings.}
\label{tab:celeba-table2}
\fontsize{7.3}{8.8}\selectfont
\setlength{\tabcolsep}{0.5pt}
\renewcommand{\arraystretch}{1.45}
\resizebox{\textwidth}{!}{%
\begin{tabular}{@{}l|rrr|rrr|rrr|rrr|rrr|rrr|rrr@{}}
\toprule
Methods & \multicolumn{3}{c|}{$t=10\%$} & \multicolumn{3}{c|}{$t=20\%$} & \multicolumn{3}{c|}{$t=40\%$} & \multicolumn{3}{c|}{$t=60\%$} & \multicolumn{3}{c|}{$t=80\%$} & \multicolumn{3}{c|}{$t=100\%$} & \multicolumn{3}{c}{Avg}\\
 & mAP & CF1 & OF1 & mAP & CF1 & OF1 & mAP & CF1 & OF1 & mAP & CF1 & OF1 & mAP & CF1 & OF1 & mAP & CF1 & OF1 & mAP & CF1 & OF1\\
\midrule
Fed-DualCoOp & \underline{61.87} & 59.01 & 71.98 & \underline{57.68} & 55.31 & \underline{68.94} & 51.79 & 49.09 & 65.97 & 47.76 & 46.07 & 63.39 & 44.73 & 43.92 & 60.50 & 43.03 & 42.45 & 59.27 & 51.14 & 49.31 & 65.01\\
Fed-SCPNet & 40.22 & 40.28 & 51.11 & 37.02 & 37.27 & 45.29 & 37.87 & 37.24 & 42.67 & 39.90 & 39.33 & 44.16 & 39.74 & 39.40 & 44.04 & 39.66 & 39.26 & 43.66 & 39.07 & 38.80 & 45.16\\
Fed-MaPLe & 61.83 & \underline{61.22} & \underline{72.23} & 55.77 & \underline{55.99} & 68.23 & \underline{53.02} & \underline{53.57} & \underline{66.34} & \underline{50.29} & \underline{50.71} & \underline{64.18} & 48.84 & 49.25 & \underline{62.94} & 47.54 & 48.35 & 61.84 & \underline{52.88} & \underline{53.18} & \underline{65.96}\\
FedPGP & 51.08 & 52.00 & 65.14 & 46.94 & 48.41 & 60.94 & 43.86 & 44.45 & 57.19 & 40.17 & 41.57 & 53.08 & 37.83 & 39.23 & 48.95 & 36.99 & 37.94 & 46.58 & 42.81 & 43.93 & 55.31\\
Fed-TCP & 57.27 & 57.57 & 69.49 & 54.46 & 55.25 & 67.85 & 51.36 & 52.46 & 65.49 & 49.27 & 50.60 & 63.88 & 47.56 & \underline{49.34} & 62.46 & 46.79 & \underline{48.77} & \underline{62.07} & 51.12 & 52.33 & 65.21\\
FedTPG & 52.04 & 52.06 & 65.11 & 51.90 & 51.74 & 64.89 & 47.69 & 48.27 & 63.18 & 46.82 & 47.39 & 62.56 & 45.60 & 45.64 & 62.37 & 44.23 & 44.28 & 61.62 & 48.05 & 48.23 & 63.29\\
Fed-PosCoOp & 55.34 & 51.54 & 59.04 & 52.84 & 51.53 & 59.89 & 50.89 & 51.71 & 60.56 & 46.48 & 48.51 & 60.32 & 44.45 & 46.78 & 59.64 & 42.88 & 45.32 & 59.19 & 48.81 & 49.23 & 59.77\\
FedAWA & 52.19 & 51.99 & 66.02 & 50.34 & 50.65 & 64.40 & 45.15 & 47.03 & 61.68 & 43.53 & 45.33 & 59.48 & 42.08 & 44.30 & 58.26 & 41.41 & 42.66 & 56.33 & 45.78 & 46.99 & 61.03\\
Fed-RAM & 51.94 & 43.33 & 63.73 & 50.07 & 49.05 & 60.06 & 49.25 & 48.44 & 57.11 & 49.20 & 46.66 & 53.19 & \underline{49.11} & 45.58 & 51.18 & \underline{49.00} & 45.02 & 50.36 & 49.76 & 46.35 & 55.94\\
FedMVP & 43.84 & 45.03 & 53.13 & 43.90 & 44.87 & 53.12 & 43.60 & 44.56 & 52.66 & 43.42 & 44.31 & 52.36 & 43.50 & 44.25 & 52.19 & 43.23 & 43.92 & 51.57 & 43.58 & 44.49 & 52.50\\
FedMPT & 54.03 & 49.64 & 62.79 & 47.98 & 45.23 & 58.40 & 43.95 & 41.40 & 57.34 & 40.99 & 40.86 & 53.87 & 39.90 & 40.11 & 51.48 & 39.68 & 40.41 & 49.56 & 44.42 & 42.94 & 55.57\\
\textbf{FedCAE} & \textbf{74.98} & \textbf{70.19} & \textbf{78.81} & \textbf{74.73} & \textbf{69.92} & \textbf{78.63} & \textbf{74.26} & \textbf{69.13} & \textbf{78.62} & \textbf{73.84} & \textbf{69.10} & \textbf{78.44} & \textbf{73.51} & \textbf{68.77} & \textbf{78.30} & \textbf{73.10} & \textbf{68.96} & \textbf{78.04} & \textbf{74.07} & \textbf{69.34} & \textbf{78.47}\\
\rowcolor{black!5}
\textcolor{red}{$\Delta$ vs. best baseline} & \textcolor{red}{\textbf{+13.11}} & \textcolor{red}{\textbf{+8.96}} & \textcolor{red}{\textbf{+6.58}} & \textcolor{red}{\textbf{+17.05}} & \textcolor{red}{\textbf{+13.93}} & \textcolor{red}{\textbf{+9.69}} & \textcolor{red}{\textbf{+21.24}} & \textcolor{red}{\textbf{+15.56}} & \textcolor{red}{\textbf{+12.28}} & \textcolor{red}{\textbf{+23.55}} & \textcolor{red}{\textbf{+18.39}} & \textcolor{red}{\textbf{+14.26}} & \textcolor{red}{\textbf{+24.40}} & \textcolor{red}{\textbf{+19.42}} & \textcolor{red}{\textbf{+15.36}} & \textcolor{red}{\textbf{+24.10}} & \textcolor{red}{\textbf{+20.18}} & \textcolor{red}{\textbf{+15.97}} & \textcolor{red}{\textbf{+21.19}} & \textcolor{red}{\textbf{+16.16}} & \textcolor{red}{\textbf{+12.51}}\\
\bottomrule
\end{tabular}%
}
\end{table*}

%% file: sec/table_10_celeba_table3.tex
\begin{table*}[t]
\centering
\caption{\textbf{CelebA results under heterogeneous client-label visibility.} The five settings use 10 clients and 20 communication rounds, with two active clients and 1,280 sampled images per round. Headers report realized pairwise-Jaccard heterogeneity. Entries are test-set percentages. We underline the strongest of the other 11 methods in each column, bold FedCAE, and report its gain over that baseline in percentage points. Avg is the arithmetic mean over the displayed settings.}
\label{tab:celeba-table3}
\fontsize{7.3}{8.8}\selectfont
\setlength{\tabcolsep}{0.5pt}
\renewcommand{\arraystretch}{1.45}
\resizebox{\textwidth}{!}{%
\begin{tabular}{@{}l|rrr|rrr|rrr|rrr|rrr|rrr@{}}
\toprule
Methods & \multicolumn{3}{c|}{$H=0.000$} & \multicolumn{3}{c|}{$H=0.250$} & \multicolumn{3}{c|}{$H=0.500$} & \multicolumn{3}{c|}{$H=0.750$} & \multicolumn{3}{c|}{$H=1.000$} & \multicolumn{3}{c}{Avg}\\
 & mAP & CF1 & OF1 & mAP & CF1 & OF1 & mAP & CF1 & OF1 & mAP & CF1 & OF1 & mAP & CF1 & OF1 & mAP & CF1 & OF1\\
\midrule
Fed-DualCoOp & \underline{56.64} & 54.08 & \underline{68.56} & 55.14 & 53.04 & 67.55 & 54.94 & 53.27 & 66.48 & \underline{53.84} & 51.99 & \underline{66.44} & \underline{49.77} & \underline{47.76} & \underline{59.57} & \underline{54.07} & 52.03 & \underline{65.72}\\
Fed-SCPNet & 36.20 & 36.08 & 42.37 & 36.57 & 36.18 & 42.40 & 35.87 & 35.67 & 41.73 & 37.97 & 37.16 & 42.45 & 39.63 & 39.30 & 43.67 & 37.25 & 36.88 & 42.52\\
Fed-MaPLe & 54.39 & 54.13 & 68.14 & 54.53 & \underline{54.94} & \underline{67.99} & 53.39 & 53.72 & \underline{67.37} & 52.34 & \underline{52.97} & 64.95 & 46.52 & 45.62 & 57.68 & 52.23 & \underline{52.28} & 65.23\\
FedPGP & 46.54 & 47.92 & 60.76 & 46.03 & 47.57 & 60.13 & 46.61 & 48.52 & 60.60 & 45.98 & 46.61 & 59.98 & 45.65 & 44.28 & 51.48 & 46.16 & 46.98 & 58.59\\
Fed-TCP & 54.84 & \underline{55.57} & 68.00 & 53.80 & 54.86 & 67.02 & 52.37 & 53.22 & 66.35 & 49.57 & 50.69 & 63.46 & 44.13 & 45.54 & 55.96 & 50.94 & 51.97 & 64.16\\
FedTPG & 50.27 & 50.44 & 64.66 & 49.32 & 50.13 & 64.20 & 48.14 & 49.43 & 62.69 & 45.83 & 47.10 & 61.62 & 43.21 & 41.58 & 56.82 & 47.36 & 47.74 & 62.00\\
Fed-PosCoOp & 55.63 & 52.85 & 57.14 & \underline{56.45} & 54.00 & 58.66 & \underline{55.24} & \underline{55.01} & 61.19 & 50.31 & 51.16 & 59.01 & 40.19 & 41.86 & 55.23 & 51.57 & 50.98 & 58.24\\
FedAWA & 51.33 & 52.22 & 64.41 & 50.36 & 51.91 & 63.66 & 49.26 & 51.06 & 63.32 & 45.38 & 45.41 & 60.57 & 44.43 & 43.08 & 55.71 & 48.15 & 48.74 & 61.54\\
Fed-RAM & 49.75 & 49.02 & 59.77 & 49.64 & 49.44 & 59.37 & 49.73 & 48.92 & 59.45 & 49.69 & 48.51 & 57.55 & 49.59 & 45.99 & 53.09 & 49.68 & 48.38 & 57.85\\
FedMVP & 43.41 & 44.94 & 53.65 & 43.19 & 44.50 & 52.44 & 42.80 & 43.92 & 50.90 & 42.18 & 42.31 & 47.99 & 40.89 & 39.53 & 43.50 & 42.49 & 43.04 & 49.70\\
FedMPT & 47.99 & 45.23 & 58.68 & 47.35 & 43.64 & 58.40 & 46.00 & 43.91 & 58.15 & 43.48 & 44.06 & 55.60 & 40.05 & 39.83 & 48.29 & 44.98 & 43.34 & 55.82\\
\textbf{FedCAE} & \textbf{63.79} & \textbf{62.00} & \textbf{72.83} & \textbf{64.26} & \textbf{62.40} & \textbf{73.02} & \textbf{63.52} & \textbf{61.99} & \textbf{72.85} & \textbf{61.98} & \textbf{60.08} & \textbf{72.09} & \textbf{54.31} & \textbf{52.22} & \textbf{64.38} & \textbf{61.57} & \textbf{59.74} & \textbf{71.04}\\
\rowcolor{black!5}
\textcolor{red}{$\Delta$ vs. best baseline} & \textcolor{red}{\textbf{+7.15}} & \textcolor{red}{\textbf{+6.43}} & \textcolor{red}{\textbf{+4.28}} & \textcolor{red}{\textbf{+7.81}} & \textcolor{red}{\textbf{+7.46}} & \textcolor{red}{\textbf{+5.03}} & \textcolor{red}{\textbf{+8.27}} & \textcolor{red}{\textbf{+6.98}} & \textcolor{red}{\textbf{+5.48}} & \textcolor{red}{\textbf{+8.14}} & \textcolor{red}{\textbf{+7.11}} & \textcolor{red}{\textbf{+5.65}} & \textcolor{red}{\textbf{+4.53}} & \textcolor{red}{\textbf{+4.45}} & \textcolor{red}{\textbf{+4.81}} & \textcolor{red}{\textbf{+7.50}} & \textcolor{red}{\textbf{+7.46}} & \textcolor{red}{\textbf{+5.31}}\\
\bottomrule
\end{tabular}%
}
\end{table*}

%% file: sec/table_11_pa100k_table2.tex
\begin{table*}[t]
\centering
\caption{\textbf{PA-100K client-count sweep across six settings.} Results use 5,000 training images sampled per round for 20 pilot and 20 refit rounds. The six settings use $K=3,5,10,16,21,26$ clients, respectively. Entries are test-set percentages. We underline the strongest of the other 11 methods in each column, bold FedCAE, and report its gain over that baseline in percentage points. Avg is the arithmetic mean over the displayed settings.}
\label{tab:pa100k-table2}
\fontsize{7.3}{8.8}\selectfont
\setlength{\tabcolsep}{0.5pt}
\renewcommand{\arraystretch}{1.45}
\resizebox{\textwidth}{!}{%
\begin{tabular}{@{}l|rrr|rrr|rrr|rrr|rrr|rrr|rrr@{}}
\toprule
Methods & \multicolumn{3}{c|}{$t=10\%$} & \multicolumn{3}{c|}{$t=20\%$} & \multicolumn{3}{c|}{$t=40\%$} & \multicolumn{3}{c|}{$t=60\%$} & \multicolumn{3}{c|}{$t=80\%$} & \multicolumn{3}{c|}{$t=100\%$} & \multicolumn{3}{c}{Avg}\\
 & mAP & CF1 & OF1 & mAP & CF1 & OF1 & mAP & CF1 & OF1 & mAP & CF1 & OF1 & mAP & CF1 & OF1 & mAP & CF1 & OF1 & mAP & CF1 & OF1\\
\midrule
Fed-DualCoOp & 40.45 & 39.23 & 67.75 & \underline{39.30} & 38.15 & 65.85 & \underline{35.01} & 34.03 & \underline{63.42} & \underline{33.17} & 33.94 & 60.96 & 32.24 & 32.81 & \underline{60.81} & 31.42 & 31.33 & \underline{60.75} & \underline{35.26} & 34.92 & 63.26\\
Fed-SCPNet & 26.34 & 28.00 & 49.45 & 25.87 & 29.71 & 47.13 & 25.33 & 28.94 & 41.26 & 25.23 & 29.70 & 35.96 & 26.31 & 29.30 & 37.46 & 26.53 & 29.54 & 37.54 & 25.93 & 29.20 & 41.47\\
Fed-MaPLe & \underline{41.17} & \underline{40.14} & \underline{70.24} & 37.16 & 36.63 & \underline{67.45} & 33.15 & 34.86 & 62.45 & 31.05 & 33.38 & \underline{61.06} & 30.10 & 32.65 & 59.68 & 29.71 & 32.16 & 59.61 & 33.72 & 34.97 & \underline{63.42}\\
FedPGP & 29.87 & 30.96 & 61.34 & 31.44 & 23.54 & 59.35 & 29.39 & 31.90 & 58.37 & 27.74 & 30.97 & 54.39 & 27.37 & 29.92 & 53.86 & 26.84 & 29.44 & 52.33 & 28.77 & 29.46 & 56.61\\
Fed-TCP & 32.50 & 35.14 & 61.08 & 31.94 & 34.67 & 60.18 & 30.89 & 33.97 & 58.45 & 30.09 & 33.43 & 57.09 & 29.63 & 33.05 & 56.52 & 29.26 & 32.75 & 56.07 & 30.72 & 33.83 & 58.23\\
FedTPG & 34.89 & 36.13 & 61.09 & 32.75 & 34.16 & 61.78 & 31.29 & 33.65 & 60.20 & 30.28 & 32.91 & 59.46 & 30.05 & 33.27 & 58.27 & 29.71 & 32.86 & 57.96 & 31.49 & 33.83 & 59.79\\
Fed-PosCoOp & 36.58 & 39.27 & 61.43 & 35.76 & \underline{38.38} & 62.46 & 31.90 & \underline{35.88} & 59.47 & 31.03 & \underline{34.30} & 58.34 & 28.86 & \underline{33.52} & 59.84 & 28.96 & \underline{33.46} & 59.03 & 32.18 & \underline{35.80} & 60.10\\
FedAWA & 36.47 & 37.02 & 64.42 & 32.86 & 33.90 & 62.28 & 31.24 & 33.34 & 60.34 & 29.96 & 33.00 & 58.64 & 29.64 & 32.62 & 58.39 & 29.36 & 32.18 & 57.47 & 31.59 & 33.68 & 60.26\\
Fed-RAM & 34.51 & 32.68 & 63.72 & 33.64 & 31.94 & 62.33 & 32.93 & 31.56 & 60.01 & 32.81 & 31.34 & 54.48 & \underline{32.75} & 32.39 & 52.46 & \underline{32.63} & 32.61 & 50.81 & 33.21 & 32.09 & 57.30\\
FedMVP & 28.81 & 31.75 & 50.60 & 28.82 & 31.69 & 50.06 & 28.72 & 31.50 & 49.24 & 28.53 & 31.57 & 48.34 & 28.44 & 31.63 & 47.30 & 28.33 & 31.45 & 46.79 & 28.61 & 31.60 & 48.72\\
FedMPT & 35.43 & 32.99 & 61.20 & 32.92 & 32.36 & 59.78 & 30.12 & 31.97 & 59.10 & 28.50 & 29.87 & 55.53 & 28.21 & 29.55 & 50.56 & 28.09 & 29.93 & 47.25 & 30.55 & 31.11 & 55.57\\
\textbf{FedCAE} & \textbf{47.83} & \textbf{44.65} & \textbf{72.60} & \textbf{47.85} & \textbf{44.60} & \textbf{72.58} & \textbf{47.74} & \textbf{44.54} & \textbf{73.12} & \textbf{47.28} & \textbf{44.58} & \textbf{72.91} & \textbf{46.97} & \textbf{44.26} & \textbf{72.98} & \textbf{46.72} & \textbf{44.17} & \textbf{72.89} & \textbf{47.40} & \textbf{44.47} & \textbf{72.85}\\
\rowcolor{black!5}
\textcolor{red}{$\Delta$ vs. best baseline} & \textcolor{red}{\textbf{+6.66}} & \textcolor{red}{\textbf{+4.51}} & \textcolor{red}{\textbf{+2.35}} & \textcolor{red}{\textbf{+8.56}} & \textcolor{red}{\textbf{+6.22}} & \textcolor{red}{\textbf{+5.13}} & \textcolor{red}{\textbf{+12.73}} & \textcolor{red}{\textbf{+8.65}} & \textcolor{red}{\textbf{+9.70}} & \textcolor{red}{\textbf{+14.11}} & \textcolor{red}{\textbf{+10.28}} & \textcolor{red}{\textbf{+11.85}} & \textcolor{red}{\textbf{+14.23}} & \textcolor{red}{\textbf{+10.74}} & \textcolor{red}{\textbf{+12.18}} & \textcolor{red}{\textbf{+14.09}} & \textcolor{red}{\textbf{+10.71}} & \textcolor{red}{\textbf{+12.15}} & \textcolor{red}{\textbf{+12.14}} & \textcolor{red}{\textbf{+8.66}} & \textcolor{red}{\textbf{+9.43}}\\
\bottomrule
\end{tabular}%
}
\end{table*}

%% file: sec/table_12_pa100k_table3.tex
\begin{table*}[t]
\centering
\caption{\textbf{PA-100K results under heterogeneous client-label visibility.} The five settings use 10 clients and 20 communication rounds, with two active clients and 1,280 sampled images per round. Headers report realized pairwise-Jaccard heterogeneity. Entries are test-set percentages. We underline the strongest of the other 11 methods in each column, bold FedCAE, and report its gain over that baseline in percentage points. Avg is the arithmetic mean over the displayed settings.}
\label{tab:pa100k-table3}
\fontsize{7.3}{8.8}\selectfont
\setlength{\tabcolsep}{0.5pt}
\renewcommand{\arraystretch}{1.45}
\resizebox{\textwidth}{!}{%
\begin{tabular}{@{}l|rrr|rrr|rrr|rrr|rrr|rrr@{}}
\toprule
Methods & \multicolumn{3}{c|}{$H=0.000$} & \multicolumn{3}{c|}{$H=0.250$} & \multicolumn{3}{c|}{$H=0.500$} & \multicolumn{3}{c|}{$H=0.750$} & \multicolumn{3}{c|}{$H=1.000$} & \multicolumn{3}{c}{Avg}\\
 & mAP & CF1 & OF1 & mAP & CF1 & OF1 & mAP & CF1 & OF1 & mAP & CF1 & OF1 & mAP & CF1 & OF1 & mAP & CF1 & OF1\\
\midrule
Fed-DualCoOp & \underline{34.89} & \underline{35.55} & 61.54 & \underline{33.73} & 33.38 & 61.90 & \underline{33.83} & \underline{33.65} & 60.46 & 31.16 & 30.46 & 54.64 & 30.14 & 30.11 & 46.36 & \underline{32.75} & \underline{32.63} & 56.98\\
Fed-SCPNet & 25.32 & 29.15 & 36.71 & 25.55 & 29.20 & 36.33 & 25.24 & 29.89 & 35.51 & 25.55 & 29.47 & 36.63 & 26.70 & 29.57 & 37.44 & 25.67 & 29.46 & 36.52\\
Fed-MaPLe & 31.84 & 33.41 & \underline{63.51} & 32.06 & \underline{34.14} & \underline{62.05} & 30.75 & 31.88 & \underline{61.53} & 30.22 & 30.20 & \underline{56.97} & 29.17 & 30.03 & 47.51 & 30.81 & 31.93 & \underline{58.31}\\
FedPGP & 29.24 & 31.48 & 59.84 & 28.89 & 31.65 & 58.06 & 28.43 & 31.19 & 57.96 & 29.24 & 30.29 & 52.51 & 30.15 & \underline{31.58} & 47.63 & 29.19 & 31.24 & 55.20\\
Fed-TCP & 30.57 & 33.95 & 58.37 & 30.35 & 33.34 & 59.05 & 29.73 & 32.88 & 57.62 & 28.65 & \underline{32.08} & 52.18 & 27.56 & 30.42 & 47.35 & 29.37 & 32.53 & 54.92\\
FedTPG & 30.47 & 33.32 & 58.28 & 30.70 & 33.18 & 59.45 & 31.35 & 32.87 & 58.58 & 29.58 & 31.78 & 54.26 & 28.21 & 30.86 & 50.69 & 30.06 & 32.40 & 56.25\\
Fed-PosCoOp & 32.51 & 34.07 & 55.96 & 32.25 & 33.55 & 57.48 & 31.71 & 32.62 & 60.31 & 29.23 & 31.52 & 54.46 & 26.43 & 29.96 & 51.73 & 30.43 & 32.34 & 55.99\\
FedAWA & 30.08 & 33.23 & 58.63 & 30.35 & 33.02 & 58.94 & 30.12 & 33.47 & 57.48 & 29.65 & 31.50 & 55.87 & 26.68 & 30.58 & \underline{53.20} & 29.38 & 32.36 & 56.83\\
Fed-RAM & 32.87 & 31.12 & 59.64 & 32.86 & 30.32 & 59.55 & 32.70 & 30.97 & 58.19 & \underline{32.54} & 28.83 & 51.77 & \underline{32.19} & 25.78 & 45.83 & 32.63 & 29.40 & 55.00\\
FedMVP & 28.96 & 31.69 & 48.85 & 28.92 & 31.62 & 48.23 & 28.60 & 31.56 & 46.93 & 28.12 & 30.33 & 42.83 & 27.30 & 29.74 & 37.78 & 28.38 & 30.99 & 44.92\\
FedMPT & 29.86 & 33.06 & 58.02 & 29.21 & 32.34 & 58.94 & 28.78 & 31.33 & 58.02 & 28.48 & 31.83 & 48.48 & 27.62 & 29.03 & 47.92 & 28.79 & 31.52 & 54.28\\
\textbf{FedCAE} & \textbf{40.65} & \textbf{41.02} & \textbf{66.70} & \textbf{41.18} & \textbf{41.07} & \textbf{66.44} & \textbf{40.95} & \textbf{40.66} & \textbf{66.85} & \textbf{38.05} & \textbf{36.83} & \textbf{64.54} & \textbf{33.44} & \textbf{33.99} & \textbf{61.31} & \textbf{38.86} & \textbf{38.72} & \textbf{65.17}\\
\rowcolor{black!5}
\textcolor{red}{$\Delta$ vs. best baseline} & \textcolor{red}{\textbf{+5.76}} & \textcolor{red}{\textbf{+5.46}} & \textcolor{red}{\textbf{+3.19}} & \textcolor{red}{\textbf{+7.46}} & \textcolor{red}{\textbf{+6.93}} & \textcolor{red}{\textbf{+4.39}} & \textcolor{red}{\textbf{+7.12}} & \textcolor{red}{\textbf{+7.01}} & \textcolor{red}{\textbf{+5.32}} & \textcolor{red}{\textbf{+5.51}} & \textcolor{red}{\textbf{+4.75}} & \textcolor{red}{\textbf{+7.56}} & \textcolor{red}{\textbf{+1.25}} & \textcolor{red}{\textbf{+2.41}} & \textcolor{red}{\textbf{+8.11}} & \textcolor{red}{\textbf{+6.11}} & \textcolor{red}{\textbf{+6.08}} & \textcolor{red}{\textbf{+6.85}}\\
\bottomrule
\end{tabular}%
}
\end{table*}

%% file: main.bib
@inproceedings{radford2021clip,
  title={Learning Transferable Visual Models From Natural Language Supervision},
  author={Radford, Alec and Kim, Jong Wook and Hallacy, Chris and Ramesh, Aditya and Goh, Gabriel and Agarwal, Sandhini and Sastry, Girish and Askell, Amanda and Mishkin, Pamela and Clark, Jack and Krueger, Gretchen and Sutskever, Ilya},
  booktitle={International Conference on Machine Learning},
  pages={8748--8763}, year={2021}, organization={PMLR},
  url={https://proceedings.mlr.press/v139/radford21a.html}
}

@article{zhou2022coop,
  title={Learning to Prompt for Vision-Language Models},
  author={Zhou, Kaiyang and Yang, Jingkang and Loy, Chen Change and Liu, Ziwei},
  journal={International Journal of Computer Vision},
  volume={130}, number={9}, pages={2337--2348}, year={2022},
  doi={10.1007/s11263-022-01653-1}
}

@inproceedings{zhou2022cocoop,
  title={Conditional Prompt Learning for Vision-Language Models},
  author={Zhou, Kaiyang and Yang, Jingkang and Loy, Chen Change and Liu, Ziwei},
  booktitle={IEEE/CVF Conference on Computer Vision and Pattern Recognition},
  pages={16816--16825}, year={2022}
}

@inproceedings{khattak2023maple,
  title={{MaPLe}: Multi-Modal Prompt Learning},
  author={Khattak, Muhammad Uzair and Rasheed, Hanoona and Maaz, Muhammad and Khan, Salman and Khan, Fahad Shahbaz},
  booktitle={IEEE/CVF Conference on Computer Vision and Pattern Recognition},
  pages={19113--19122}, year={2023}
}

@inproceedings{sun2022dualcoop,
  title={{DualCoOp}: Fast Adaptation to Multi-Label Recognition with Limited Annotations},
  author={Sun, Ximeng and Hu, Ping and Saenko, Kate},
  booktitle={Advances in Neural Information Processing Systems},
  volume={35}, pages={30569--30582}, year={2022}
}

@inproceedings{ridnik2021asl,
  title={Asymmetric Loss For Multi-Label Classification},
  author={Ridnik, Tal and Ben-Baruch, Emanuel and Zamir, Nadav and Noy, Asaf and Friedman, Itamar and Protter, Matan and Zelnik-Manor, Lihi},
  booktitle={IEEE/CVF International Conference on Computer Vision},
  pages={82--91}, year={2021}
}

@article{everingham2010voc,
  title={The {PASCAL} Visual Object Classes ({VOC}) Challenge},
  author={Everingham, Mark and {Van Gool}, Luc and Williams, Christopher K. I. and Winn, John and Zisserman, Andrew},
  journal={International Journal of Computer Vision},
  volume={88}, number={2}, pages={303--338}, year={2010},
  doi={10.1007/s11263-009-0275-4}
}

@inproceedings{fedmptcode,
  author={Wang, Xucong and Wang, Pengkun and Zhao, Zhe and Yu, Liheng and Wang, Shuang and Wang, Yang},
  title={{FedMPT}: Federated Multi-label Prompt Tuning of Vision-Language Models},
  booktitle={Proceedings of the IEEE/CVF Conference on Computer Vision and Pattern Recognition},
  year={2026}
}

@inproceedings{selvaraju2017gradcam,
  title={Grad-CAM: Visual Explanations from Deep Networks via Gradient-Based Localization},
  author={Selvaraju, Ramprasaath R. and Cogswell, Michael and Das, Abhishek and Vedantam, Ramakrishna and Parikh, Devi and Batra, Dhruv},
  booktitle={Proceedings of the IEEE International Conference on Computer Vision},
  pages={618--626},
  year={2017}
}

@inproceedings{benbaruch2022scob,
  title={{Multi-Label Classification With Partial Annotations Using Class-Aware Selective Loss}},
  author={Ben-Baruch, Emanuel and Ridnik, Tal and Friedman, Itamar and Ben-Cohen, Avi and Zamir, Nadav and Noy, Asaf and Zelnik-Manor, Lihi},
  booktitle={Proceedings of the IEEE/CVF Conference on Computer Vision and Pattern Recognition},
  pages={4764--4772},
  year={2022},
  url={https://openaccess.thecvf.com/content/CVPR2022/html/Ben-Baruch_Multi-Label_Classification_With_Partial_Annotations_Using_Class-Aware_Selective_Loss_CVPR_2022_paper.html}
}

@inproceedings{bonawitz2017secure,
  title={{Practical Secure Aggregation for Privacy-Preserving Machine Learning}},
  author={Bonawitz, Keith and Ivanov, Vladimir and Kreuter, Ben and Marcedone, Antonio and McMahan, H. Brendan and Patel, Sarvar and Ramage, Daniel and Segal, Aaron and Seth, Karn},
  booktitle={ACM SIGSAC Conference on Computer and Communications Security},
  pages={1175--1191},
  year={2017},
  doi={10.1145/3133956.3133982}
}

@inproceedings{chen2019mlgcn,
  title={{Multi-Label Image Recognition With Graph Convolutional Networks}},
  author={Chen, Zhao-Min and Wei, Xiu-Shen and Wang, Peng and Guo, Yanwen},
  booktitle={Proceedings of the IEEE/CVF Conference on Computer Vision and Pattern Recognition},
  pages={5177--5186},
  year={2019},
  url={https://openaccess.thecvf.com/content_CVPR_2019/html/Chen_Multi-Label_Image_Recognition_With_Graph_Convolutional_Networks_CVPR_2019_paper.html}
}

@inproceedings{chua2009nus,
  title={{NUS-WIDE: a real-world web image database from National University of Singapore}},
  author={Chua, Tat-Seng and Tang, Jinhui and Hong, Richang and Li, Haojie and Luo, Zhiping and Zheng, Yantao},
  booktitle={ACM International Conference on Image and Video Retrieval},
  pages={1--9},
  year={2009},
  doi={10.1145/1646396.1646452}
}

@InProceedings{collins2021fedrep,
  title={{Exploiting Shared Representations for Personalized Federated Learning}},
  author={Collins, Liam and Hassani, Hamed and Mokhtari, Aryan and Shakkottai, Sanjay},
  booktitle={Proceedings of the 38th International Conference on Machine Learning},
  publisher={PMLR},
  volume={139},
  pages={2089--2099},
  year={2021},
  url={https://proceedings.mlr.press/v139/collins21a.html}
}

@inproceedings{deng2024fedpgp,
  title={{Unlocking the Potential of Prompt-Tuning in Bridging Generalized and Personalized Federated Learning}},
  author={Deng, Wenlong and Thrampoulidis, Christos and Li, Xiaoxiao},
  booktitle={Proceedings of the IEEE/CVF Conference on Computer Vision and Pattern Recognition},
  pages={6087--6097},
  year={2024},
  url={https://openaccess.thecvf.com/content/CVPR2024/html/Deng_Unlocking_the_Potential_of_Prompt-Tuning_in_Bridging_Generalized_and_Personalized_CVPR_2024_paper.html}
}

@article{guo2024promptfl,
  title={{PromptFL: Let Federated Participants Cooperatively Learn Prompts Instead of Models -- Federated Learning in Age of Foundation Model}},
  author={Guo, Tao and Guo, Song and Wang, Junxiao and Tang, Xueyang and Xu, Wenchao},
  journal={IEEE Transactions on Mobile Computing},
  volume={23},
  number={5},
  pages={5179--5194},
  year={2024},
  doi={10.1109/tmc.2023.3302410}
}

@InProceedings{karimireddy2020scaffold,
  title={{{SCAFFOLD}: Stochastic Controlled Averaging for Federated Learning}},
  author={Karimireddy, Sai Praneeth and Kale, Satyen and Mohri, Mehryar and Reddi, Sashank and Stich, Sebastian and Suresh, Ananda Theertha},
  booktitle={Proceedings of the 37th International Conference on Machine Learning},
  publisher={PMLR},
  volume={119},
  pages={5132--5143},
  year={2020},
  url={https://proceedings.mlr.press/v119/karimireddy20a.html}
}

@inproceedings{li2020fedprox,
  title={{Federated Optimization in Heterogeneous Networks}},
  author={Li, Tian and Sahu, Anit Kumar and Zaheer, Manzil and Sanjabi, Maziar and Talwalkar, Ameet and Smith, Virginia},
  booktitle={Proceedings of Machine Learning and Systems},
  year={2020},
  url={https://arxiv.org/abs/1812.06127}
}

@inproceedings{li2021fedbn,
  title={{FedBN: Federated Learning on Non-IID Features via Local Batch Normalization}},
  author={Li, Xiaoxiao and Jiang, Meirui and Zhang, Xiaofei and Kamp, Michael and Dou, Qi},
  booktitle={International Conference on Learning Representations},
  year={2021},
  url={https://arxiv.org/abs/2102.07623}
}

@inproceedings{li2021moon,
  title={{Model-Contrastive Federated Learning}},
  author={Li, Qinbin and He, Bingsheng and Song, Dawn},
  booktitle={Proceedings of the IEEE/CVF Conference on Computer Vision and Pattern Recognition},
  pages={10713--10722},
  year={2021},
  url={https://openaccess.thecvf.com/content/CVPR2021/html/Li_Model-Contrastive_Federated_Learning_CVPR_2021_paper.html}
}

@inproceedings{li2023patchct,
  title={{PatchCT: Aligning Patch Set and Label Set with Conditional Transport for Multi-Label Image Classification}},
  author={Li, Miaoge and Wang, Dongsheng and Liu, Xinyang and Zeng, Zequn and Lu, Ruiying and Chen, Bo and Zhou, Mingyuan},
  booktitle={Proceedings of the IEEE/CVF International Conference on Computer Vision},
  pages={15348--15358},
  year={2023},
  url={https://openaccess.thecvf.com/content/ICCV2023/html/Li_PatchCT_Aligning_Patch_Set_and_Label_Set_with_Conditional_Transport_ICCV_2023_paper.html}
}

@inproceedings{li2024fedotp,
  title={{Global and Local Prompts Cooperation via Optimal Transport for Federated Learning}},
  author={Li, Hongxia and Huang, Wei and Wang, Jingya and Shi, Ye},
  booktitle={Proceedings of the IEEE/CVF Conference on Computer Vision and Pattern Recognition},
  pages={12151--12161},
  year={2024},
  url={https://openaccess.thecvf.com/content/CVPR2024/html/Li_Global_and_Local_Prompts_Cooperation_via_Optimal_Transport_for_Federated_CVPR_2024_paper.html}
}

@inproceedings{lin2014coco,
  title={{Microsoft COCO: Common Objects in Context}},
  author={Lin, Tsung-Yi and Maire, Michael and Belongie, Serge and Hays, James and Perona, Pietro and Ramanan, Deva and Doll{\'a}r, Piotr and Zitnick, C. Lawrence},
  booktitle={European Conference on Computer Vision},
  pages={740--755},
  year={2014},
  doi={10.1007/978-3-319-10602-1_48}
}

@article{lu2023fedclip,
  title={{FedCLIP: Fast Generalization and Personalization for CLIP in Federated Learning}},
  author={Lu, Wang and Hu, Xixu and Wang, Jindong and Xie, Xing},
  journal={IEEE Data Engineering Bulletin},
  year={2023},
  url={https://arxiv.org/abs/2302.13485}
}

@inproceedings{ridnik2023mldecoder,
  title={{ML-Decoder: Scalable and Versatile Classification Head}},
  author={Ridnik, Tal and Sharir, Gilad and Ben-Cohen, Avi and Ben-Baruch, Emanuel and Noy, Asaf},
  booktitle={Proceedings of the IEEE/CVF Winter Conference on Applications of Computer Vision},
  pages={32--41},
  year={2023},
  url={https://openaccess.thecvf.com/content/WACV2023/html/Ridnik_ML-Decoder_Scalable_and_Versatile_Classification_Head_WACV_2023_paper.html}
}

@article{saito2015precision,
  title={{The Precision-Recall Plot Is More Informative than the ROC Plot When Evaluating Binary Classifiers on Imbalanced Datasets}},
  author={Saito, Takaya and Rehmsmeier, Marc},
  journal={PLOS ONE},
  volume={10},
  number={3},
  pages={e0118432},
  year={2015},
  doi={10.1371/journal.pone.0118432}
}

@inproceedings{wang2016cnnrnn,
  title={{CNN-RNN: A Unified Framework for Multi-Label Image Classification}},
  author={Wang, Jiang and Yang, Yi and Mao, Junhua and Huang, Zhiheng and Huang, Chang and Xu, Wei},
  booktitle={Proceedings of the IEEE Conference on Computer Vision and Pattern Recognition},
  pages={2285--2294},
  year={2016},
  url={https://openaccess.thecvf.com/content_cvpr_2016/html/Wang_CNN-RNN_A_Unified_CVPR_2016_paper.html}
}

@inproceedings{wu2020distribution,
  title={{Distribution-Balanced Loss for Multi-label Classification in Long-Tailed Datasets}},
  author={Wu, Tong and Huang, Qingqiu and Liu, Ziwei and Wang, Yu and Lin, Dahua},
  booktitle={European Conference on Computer Vision},
  pages={162--178},
  year={2020},
  doi={10.1007/978-3-030-58548-8_10}
}

@inproceedings{zhou2016cam,
  title={{Learning Deep Features for Discriminative Localization}},
  author={Zhou, Bolei and Khosla, Aditya and Lapedriza, Agata and Oliva, Aude and Torralba, Antonio},
  booktitle={Proceedings of the IEEE Conference on Computer Vision and Pattern Recognition},
  pages={2921--2929},
  year={2016},
  url={https://openaccess.thecvf.com/content_cvpr_2016/html/Zhou_Learning_Deep_Features_CVPR_2016_paper.html}
}

@inproceedings{zhu2017srrn,
  title={{Learning Spatial Regularization With Image-Level Supervisions for Multi-Label Image Classification}},
  author={Zhu, Feng and Li, Hongsheng and Ouyang, Wanli and Yu, Nenghai and Wang, Xiaogang},
  booktitle={Proceedings of the IEEE Conference on Computer Vision and Pattern Recognition},
  pages={5513--5522},
  year={2017},
  url={https://openaccess.thecvf.com/content_cvpr_2017/html/Zhu_Learning_Spatial_Regularization_CVPR_2017_paper.html}
}
